\documentclass{article}

\usepackage[preprint]{neurips_2026}

\usepackage[utf8]{inputenc} 
\usepackage[T1]{fontenc}    
\usepackage{hyperref}       
\usepackage{url}            
\usepackage{booktabs}       
\usepackage{amsfonts}       
\usepackage{nicefrac}       
\usepackage{microtype}      
\usepackage{xcolor}         
\usepackage{graphicx}
\usepackage{amsmath}
\usepackage{amssymb}
\usepackage{bbm}
\usepackage{subcaption}
\usepackage{multirow}
\usepackage{array}

\usepackage{graphicx}

\newlength{\rdLab}
\newlength{\rdImgH}
\newlength{\rdCol}                                        

\newcommand{\rdrow}[4]{%
    \noindent
    \parbox[c][\rdImgH][c]{\rdLab}{\centering\rotatebox{90}{\small\shortstack{\textbf{#1}\\[-1pt]#2}}}%
    \parbox[c][\rdImgH][c]{\rdCol}{\centering #3}%
    \parbox[c][\rdImgH][c]{\rdCol}{\centering #4}\par
    \vspace{1.5mm}}

\hypersetup{colorlinks=true, linkcolor=blue!55!black, citecolor=green!40!black, urlcolor=blue!55!black}
\newcommand{\fitbox}[1]{\resizebox{\ifdim\width>\linewidth\linewidth\else\width\fi}{!}{#1}}

\newsavebox{\resnetarchbox}
\newsavebox{\vggarchbox}

\title{Adaptive Feature Selection in CNNs \\ through a Novel Feedback Mechanism}

\author{%
  Chandan J. \\
  Indian Institute of Science\\
  Bengaluru, Karnataka, India\\
  \texttt{chandanj@iisc.ac.in}
  \And
  P. S. Sastry\\
  Indian Institute of Science \& Vidyashilp University\\
  Bengaluru, Karnataka, India\\
  \texttt{sastry@iisc.ac.in}
}

\begin{document}

\maketitle

\begin{abstract}
Convolutional neural networks (CNNs), which have achieved significant success in various visual tasks, are inspired by the architecture of the mammalian vision system. However, unlike CNNs, the visual cortex contains a substantial number of top-down or feedback connections. Inspired by this,  recent research has investigated incorporating feedback mechanisms into CNNs. In this paper, we propose a novel feedback mechanism called 'Image-Specific Feature Selection (ISFS)' that leverages feedback to utilize only a relevant subset of filters for the given image. The proposed method operates in two passes: (i) a first feed-forward pass produces an initial prediction and a high-level representation (ii) feedback generator uses these signals to generate channel-wise binary gating signals that modulate features in a second pass, which produces the final prediction. Thus the network, in effect, chooses appropriate features for each image.
Through extensive simulations, we show that the feedback improves performance both in terms of better accuracy and improved confidence calibration in classification. We show through simulations using multiple data sets and multiple architectures that the performance of ISFS is better than the state of art methods.  We also discuss some interesting aspects of this image specific feature selection mechanism.

\end{abstract}

\section{Introduction}

\label{sec:intro}
Convolutional Neural Networks (CNNs) are highly successful  in a variety of image processing tasks. Many of the  architectural features of CNNs, such as multiple layers of processing, local receptive fields of feature detectors etc. were inspired by the structure of the mammalian vision system~\cite{lecun1998gradient}. 
There are also many differences between CNNs and these vision systems.
A major difference  is the preponderance of feedback connections in the biological vision~\cite{HERZOG2020153}. It is believed that these feedback pathways are important for 
 stable visual perception~\cite{gilbert2013top}. 

Motivated by this, many researchers have explored models of CNNs with feedback for many different applications. (See, e.g., \cite{sam2018top,yan2019recurrent,cao2018feedback}). 
 In this paper we present a novel mechanism for incorporating feedback in CNNs that we term as Image Specific Feature Selection (ISFS) which leverages feedback to dynamically select a relevant subset of filters (or features) for every input image. This is a generic mechanism that can be adopted for any CNN in a classification task. We will review the feedback-CNN models in literature in the context of our proposal in the next subsection, after briefly explaining the proposed feedback mechanism.
 
In our model, the outputs of the last convolutional layer and the final (softmax) layer of the CNN are supplied to a separate feedback generator network which generates the feedback signals. 
 The feedback signals would be binary and are gated on to the outputs of the filters at different convolutional layers. This will result in the enabling of only a subset of the filters.
Since the feedback signals are generated in response to each input image, 
we call this as {\em image specific feature selection}~(ISFS).  We note that this is different from a general feature selection mechanism, where we choose (or learn) a subset of relevant features for the classification problem as a whole. The idea of ISFS is that for each image, the features appropriate for that  image should be used. (Note that every filter/ feature in the CNN may be needed for some image or the other).

We provide simulation results with multiple CNN architectures and multiple data sets to show that this feedback mechanism is interesting and is useful. The feedback indeed results in image specific feature selection: while more than 30\% of the total filters are discarded for any specific image, almost every filter is used for some image or the other. Feedback improves performance in terms of both classification accuracy as well as 
Expected Calibration Error~\cite{guo2017calibration}. We show that our ISFS compares favourably with a number of baselines from literature. We also present some empirical results to show that feedback may be resulting in more semantically focused saliency maps.

\begin{figure}[t]
    \centering

    \newcommand{\imgw}{0.22\linewidth}
    \newcommand{\imgh}{2.8cm}

    \includegraphics[height=\imgh,trim=0 0 0 25,clip]{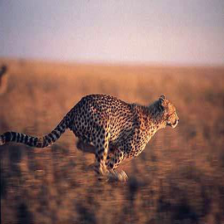} \hfill
    \includegraphics[height=\imgh,trim=0 0 0 25,clip]{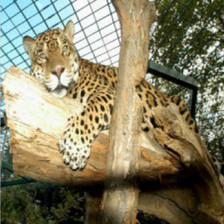} \hfill
    \includegraphics[height=\imgh,trim=0 0 0 25,clip]{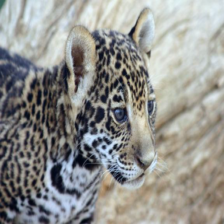} \hfill
    \includegraphics[height=\imgh,trim=0 0 0 25,clip]{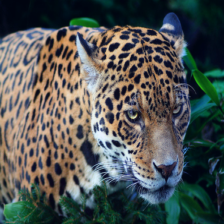}

    \vspace{0.6em}

    \includegraphics[height=\imgh]{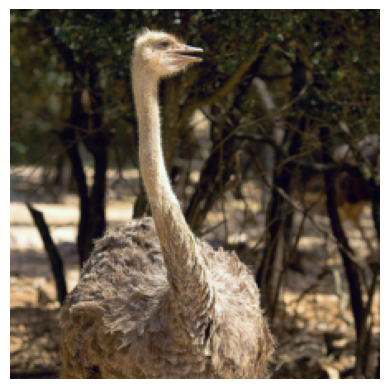} \hfill
    \includegraphics[height=\imgh]{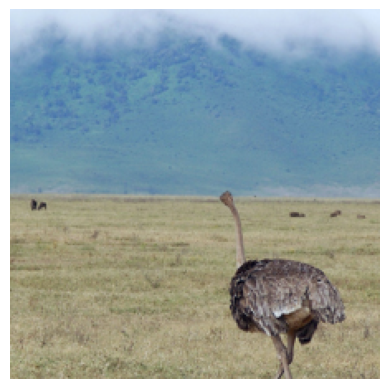} \hfill
    \includegraphics[height=\imgh]{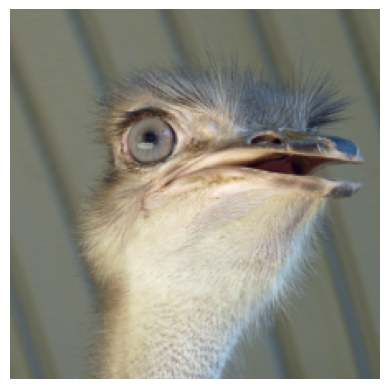} \hfill
    \includegraphics[height=\imgh]{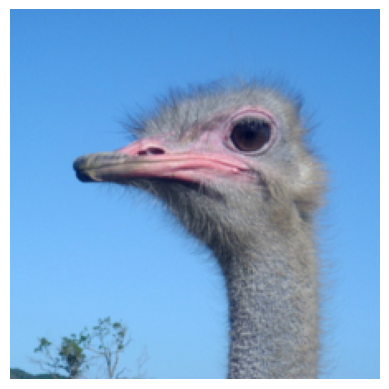}

     
    \caption{Row-1: $1^{st}$ and $2^{nd}$ are Jaguar class images with binary feedback vectors differing by 40 bits; $3^{rd}$ and $4^{th}$ are Jaguar images whose binary feedback vectors are identical. Row-2: $1^{st}$ and $2^{nd}$ are Ostrich class images with binary feedback vectors differing by 82 bits; $3^{rd}$ and $4^{th}$ are Ostrich images whose binary feedback vectors differ by 4 bits. (Images from ImageNet-10).}
    
    \label{fig:imagenet_collage_same_diff}
\end{figure}

At an anecdotal level, the image specific feature selection is intuitively satisfying as illustrated in  figure~\ref{fig:imagenet_collage_same_diff}. The figure shows two pairs of images of the same class for two classes. The subsets of filters selected for the two images in the first pair are very different while those for the second pair are almost identical. This certainly agrees with our perception of similarity of the images in each pair.

\subsection{Related Work}\label{section_2}

By feedback in CNNs, we mean a mechanism through which information computed at
higher levels of a network influences the processing performed at its earlier
levels in subsequent iterations. Feedback has been explored for a wide range of
vision problems, including object classification
\cite{konkle2023cognitive,lindsay2022bio,nayebi2022recurrent,
huang2020neural,kreiman2020beyond,yan2019recurrent,li2018learning,
nayebi2018task,zamir2017feedback,cao2015look,stollenga2014deep,
broad2024object,lou2025overlock,maniquet2025recurrent}, scene
parsing~\cite{jin2017multi,pinheiro2014recurrent},
segmentation~\cite{tomar2022fanet,cao2018feedback,li2016iterative,
kohler2024recyclenet}, crowd counting~\cite{sam2018top},
super-resolution~\cite{deng2021deep,li2019feedback}, saliency
detection~\cite{ding2022salfbnet}, object
localization~\cite{kreiman2020beyond,cao2018feedback,cao2015look},
adversarial robustness~\cite{alamia2023role,huang2020neural,
yan2019recurrent}, and object-centric representation
learning~\cite{kim2024bootstrapping}. Although these methods share the broad
principle of using information from later stages of processing to influence
earlier representations, they differ considerably in the source of the
feedback, the features that are modified, and the mechanism by which the
feedback is incorporated into the forward computation.

Many models investigated the use of higher-level
information to modify intermediate representations. In
\cite{li2018learning,stollenga2014deep}, information from higher layers is
used through attention-like mechanisms to influence the features employed for
recognition. Feedback has also been used to emphasize relevant spatial regions,
particularly for object localization~\cite{cao2015look,cao2018feedback} and
saliency detection~\cite{ding2022salfbnet}. These works establish the general
principle that representations formed during forward processing can be
subsequently modified using information available at higher levels of the
network.

A closely related direction introduces feedback through recurrent processing.
Here, intermediate representations are updated over multiple processing steps
rather than being determined by a single feed-forward computation. Nayebi et
al.~\cite{nayebi2018task} use local recurrent connections and show that
shallower recurrent networks can achieve performance comparable to
substantially deeper feed-forward residual networks. Nayebi et
al.~\cite{nayebi2022recurrent} further study recurrence as a mechanism for
reducing network size while retaining recognition performance. Other
approaches use higher-level representations to directly influence lower-level
features~\cite{kreiman2020beyond,yan2019recurrent}. Konkle et
al.~\cite{konkle2023cognitive} introduce long-range modulatory feedback from
the output space to earlier layers, while Lindsay et
al.~\cite{lindsay2022bio} study the role of feedback when recognition is
performed under degraded inputs.

Recurrent processing can involve lateral connections, top-down connections, or
a combination of the two. Maniquet et al.~\cite{maniquet2025recurrent}
systematically study these alternatives for visual recognition. In their
top-down recurrent models, higher-level representations from one time step are
propagated to lower layers during subsequent processing and combined with the
corresponding feed-forward representations. Thus, the representation of an
image evolves over successive processing steps through interactions between
feed-forward and recurrent computations.

Feedback can also be incorporated without direct recurrent connections between
successive CNN layers. Huang et al.~\cite{huang2020neural}, for example, use
the high-level representation produced by a forward CNN in a generative pathway
that reconstructs the input image. Predictive-coding approaches provide another
formulation in which higher-level information interacts with lower-level
representations~\cite{han2018deep,alamia2023role}. In these approaches,
information obtained at a later stage of processing is used to refine or
constrain representations at an earlier stage.

More recent architectures realize the same broad principle through different
forms of top-down processing. FAL-CNN~\cite{broad2024object} introduces a
Feedback Attention Ladder that propagates high-level representations through a
decoder-like feedback pathway. The resulting feedback generates spatial
attention signals that modulate the feed-forward CNN during subsequent
processing. Its feedback mechanism therefore primarily determines
\emph{where} information should be emphasized within the feature maps.
RecycleNet~\cite{kohler2024recyclenet}, in contrast, feeds the latent
representation obtained during one inference step back into an earlier part of
the network. Repeated recycling progressively updates the latent representation
and the resulting prediction.

A related strategy first obtains a coarse interpretation of an image and then
uses this information to guide more detailed processing.
OverLoCK~\cite{lou2025overlock} follows an overview-first,
look-closely-next strategy. An Overview-Net extracts coarse global information,
after which a Focus-Net performs fine-grained processing conditioned on this
information. Context-mixing dynamic convolutions are used to incorporate the
global context during the later stage. Top-down information is therefore
introduced through dedicated coarse-to-fine processing stages.

Top-down information has also been studied beyond conventional CNN
classification. Kim et al.~\cite{kim2024bootstrapping} use semantic top-down
information for object-centric representation learning, where inferred
object-level information modulates subsequent feature processing. Related
principles have been investigated in Transformer architectures. AbSViT
\cite{shi2023topdown} introduces an analysis-by-synthesis mechanism in which
high-level task information is propagated through a top-down pathway to
modulate representations in earlier Transformer layers. These methods further
illustrate the utility of modifying intermediate representations using
information obtained at higher levels of processing.

Feature modulation methods without an explicit feedback loop are also relevant
to the present work. Squeeze-and-Excitation (SE)
networks~\cite{hu2018squeeze} learn channel-wise feature weights, while
CBAM~\cite{woo2018cbam} combines channel and spatial attention. In both cases,
the intermediate representation is adapted according to the current input.
The modulation, however, is determined as part of the same feed-forward
computation and does not use information obtained after completing an initial
inference through the network.

A second closely related class of methods performs input-dependent feature or
filter selection. GaterNet~\cite{chen2019you} uses an auxiliary feed-forward
gating network---ResNet-20 for CIFAR and ResNet-18 for ImageNet---to predict
filter activation masks from the input image. The predicted masks determine the
filters used by the classification network, thereby adapting its computation
to individual images. Related approaches perform input-dependent channel
selection directly within the convolutional network. Feature Boosting and
Suppression (FBS)~\cite{gao2019dynamic} estimates channel importance from the
current features and dynamically suppresses less relevant channels during
inference. Bejnordi et al.~\cite{bejnordi2020batch} use conditional channel
gating with batch-shaping regularization to activate or deactivate feature
channels according to the input. Channel Gating~\cite{hua2019channel}
similarly performs input-dependent channel selection for computational
efficiency, while Dynamic Group Convolution~\cite{su2020dynamic} dynamically
selects input channels for different convolutional groups. More recently, CNN
Mixture-of-Depths~\cite{cakaj2024cnn} selectively processes feature channels
within convolutional blocks to provide input-dependent computation.

Related methods adapt the convolutional operation itself rather than explicitly
selecting feature channels. CondConv~\cite{yang2019condconv} constructs
input-dependent convolutional kernels by combining multiple learned expert
kernels. Dynamic Convolution~\cite{chen2020dynamic} similarly employs
input-dependent attention to aggregate multiple convolutional kernels, while
Selective Kernel Networks~\cite{li2019selective} dynamically combine
convolutional branches with different receptive fields. 

The work reported here is an attempt to explore the question: can the
high-level information obtained by processing an image through a forward CNN
be used to determine which convolutional features are relevant when processing
the same image through the same forward network? Thus in our model, the first pass is identical to processing through a standard feedforward CNN and the outputs of this CNN (both the high-level representation as well as the final logits of classification) are used in a separate network to generate the binary feedback signals to select filters in the same feed-forward CNN. In GaterNet and the
conditional computation approaches discussed above, the gating, channel
selection, or kernel adaptation is determined directly from the input image or from
features available during the current feed-forward computation. Thus one distinction of the present work lies primarily in the information used to generate feedback. In contrast to almost all the methods mentioned here, the input-dependent feature selection in ISFS is based on top-down information obtained from a preceding inference through a standard feedforward 
classification network.

One advantage of this approach is that the feedback mechanism can
be incorporated into a standard pretrained CNN without redesigning its
feed-forward architecture. FAL-CNN employs a decoder-like feedback pathway,
RecycleNet and recurrent approaches update representations through recurrent
processing, and OverLoCK uses dedicated coarse-to-fine processing stages.
GaterNet employs an auxiliary CNN to determine filter selection from the input,
whereas SE and CBAM determine soft feature modulation within the current
feed-forward computation. ISFS instead retains the original feed-forward CNN and
uses the outputs produced by it in the first pass through a separate network (which is a simple MLP) to generate the binary feedback signals to effect feature selection.  The
difference is therefore not merely whether feature modulation is hard or soft,
but also \emph{when} the information used for feature selection becomes
available and \emph{from where} that information is obtained. Apart from this, the ISFS formulation is intuitively simple and appealing as we illustrated in figure~\ref{fig:imagenet_collage_same_diff}. We also show that its performance is good when compared to current state of art.

\section{CNN with Feedback for Image Specific Feature Selection}\label{fb_gen_structure}

Consider a CNN with $L$ convolutional layers. When we incorporate feedback into the CNN, the outputs of the top layers of the CNN are used, through another network that we call {\em feedback generating} network (FBG), to generate feedback signals that modify the outputs of the lower layers in an iterative process. Let $y^l(k) = (y^l_1(k),  \ldots,  y^l_{n_l}(k)) $ denote the output of layer $l$ at $k^{th}$ iteration, where $n_l$ is the number of channels and $y^l_c(k)$ is the feature map at channel $c, \;c = 1, \cdots, n_l$. We denote by $m^l(k)$ the feedback signal at layer $l$ at $k^{th}$ iteration. 

Let $y^0(k)$ denote the input image which is same for all $k$. Now we can write the equations for $y^{l+1}(k)$, for $l=0, \cdots, L-1$, in the CNN with feedback as 
\begin{equation} 
     y^{l+1}(k) = f_{l+1} (W^{l+1} \circledast  (y^l(k) \odot m^l(k) )), 
\label{eqn:ff_fb_output}
\end{equation}
where $W^{l+1}$ is the weight tensor and $f_{l+1}$ is the activation function at this layer, and $\circledast$ represents the usual convolution operation in CNNs. The 
 $\odot$  denotes the operation by which the feedback modifies the output of a layer. 

For us, the feedback signals would be binary.
We take $m^l(k) = (m^l_1(k), \cdots, m^l_{n_l}(k))$ with $m^l_c (k) \in \{0. 1\}, \forall c, k$.  
The operation of the feedback is given by
\begin{equation*}
    y^{l}(k) \odot m^l(k) = (y^l_1(k) \otimes m^l_1(k), \cdots, y^l_{n_l}(k) \otimes m^l_{n_l}(k)) 
\end{equation*}
where $y^l_c(k) \otimes m^l_c(k)$ denotes the operation of multiplying each element of the array $y^l_c(k)$ by $m^l_c(k)$. Note that $m^l_c(k) \in \{0, 1\}$. For a specific $c$, if $m^l_c=0$, then that particular filter will not contribute any input to the next layer. Thus, only those filters whose corresponding $m^l_c$ are 1 are used at this layer. This is how the feedback results in image-specific selection of filters (or features) at each layer.

We take, for all $l$,  $m^l(1)$ to be a vector of all $1's$ so that $y^l(1) \odot m^l(1) = y^l(1), \forall l$. This will make the first iteration same as the normal pass through the (feed-forward) CNN.
After calculating $y^l(1)$ for all layers, these are used to generate $m^l(2)$ for different $l$ (using the FBGs)  which are then used to get $y^l(2)$ for all layers and so on. 

 We need to decide on the number of times we iterate through eq.(\ref{eqn:ff_fb_output}) for deciding on the final output of the network. The minimum number of iterations is 2 because, otherwise feedback has no effect. In our method here we use only two iterations and take the output of second iteration as the output of CNN with feedback. 
(Section~\ref{sec:ablation} presents ablation studies to justify this design choice).


\textbf{Remark~1}: This structure of a CNN with feedback is distinct from that of a general recurrent neural network~(RNN). 
In an RNN, each layer is a dynamical system. In contrast, our CNN with feedback is essentially the coupling of two separate feed-forward networks, whereby, after the initial pass through the forward network,  signals travel backwards through another feed-forward network so as  to enable the system to iteratively refine its representations.

\subsection{Architecture of the CNN with feedback}
The overall system consists of a forward network which is a CNN and another network to generate the feedback which is the FBG. 

For the CNN we choose standard off-the-shelf architectures. Our feedback mechanism is fairly generic and it can be incorporated into many standard CNNs. We present results with ResNet-18, ResNet-34~\cite{he2016deep} and VGG-19~\cite{simonyan2015deepconvolutionalnetworkslargescale}. In the ResNets and the VGGNet, the convolutional layers are organized into groups or blocks. For the purpose of feedback we treat the block as a single entity and  block $l$ would have a feedback vector, $m^l$. From now on, we refer to each block as a layer.

For each layer (block), $l$, we need to generate the feedback vector $m^l$.  
Thus, the number of FBGs corresponds to the number of layers receiving feedback. 
 
The network structures employed for generating feedback signals are pretty diverse in the current literature on CNNs with feedback. Some authors use a second CNN~\cite{sam2018top}, and some others use CNNs where the filters have fractional stride~\cite{huang2020neural,yan2019recurrent}. 
Some feedback-generating networks are quite non-standard~\cite{cao2018feedback}.  

To keep the FBGs simple and generic, we choose a one hidden layer feedforward network (an MLP) for all the FBGs. The feedback is generated based on the internal representation of the input image and the context of its classification. Accordingly, the input to the FBGs consists of two parts: the output of the final convolutional layer is taken through a global average pooling (GAP) module to form one part of the input to the FBG while the other part is the output of the softmax layer. Thus the dimension of the input layer in the FBG is $n_L + M$ where $n_L$ is the number of filters in the final convolutional layer and $M$ is the number of classes. All FBGs share the weight matrix from input to the hidden layer. All hidden layer nodes in the FBG use ReLU activation. The output of FBG generating $m^l$ has dimension $n_l$. So, each FBG needs to have its own output layer with appropriate dimension. All nodes in the output layer of FBG use sigmoid activation function. We use a binarizer that thresholds these outputs at $0.5$ to generate the final binary feedback vector. (Later on, we provide ablation studies to justify the binary choice for feedback and also to show that our performance gains are not sensitive to the FBG architecture). 



\begin{figure}[p]
    \centering
    \captionsetup[subfigure]{justification=centering}
    \newlength{\figH}
    \setlength{\figH}{0.78\textheight}                                
    \ifdim\figH>1.2\textwidth \setlength{\figH}{1.2\textwidth}\fi     

    \sbox0{\includegraphics[height=\figH]{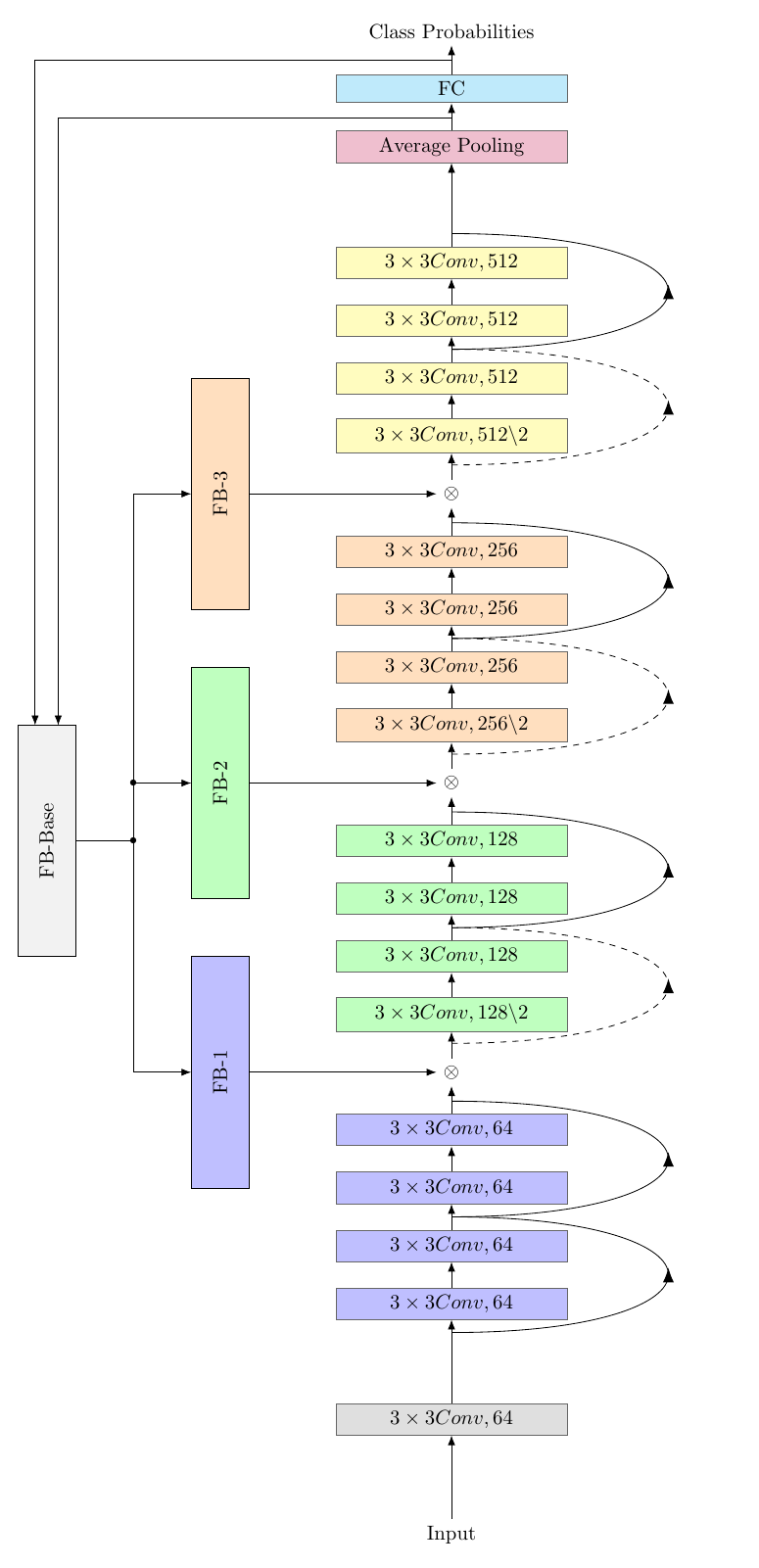}}
    \begin{subfigure}[t]{\wd0}
        \centering
        \usebox0
        \caption{ResNet-18 with feedback}
        \label{fig:ff_fb_nw}
    \end{subfigure}%
    \hspace{0.04\textwidth}%
    \sbox0{\includegraphics[height=\figH]{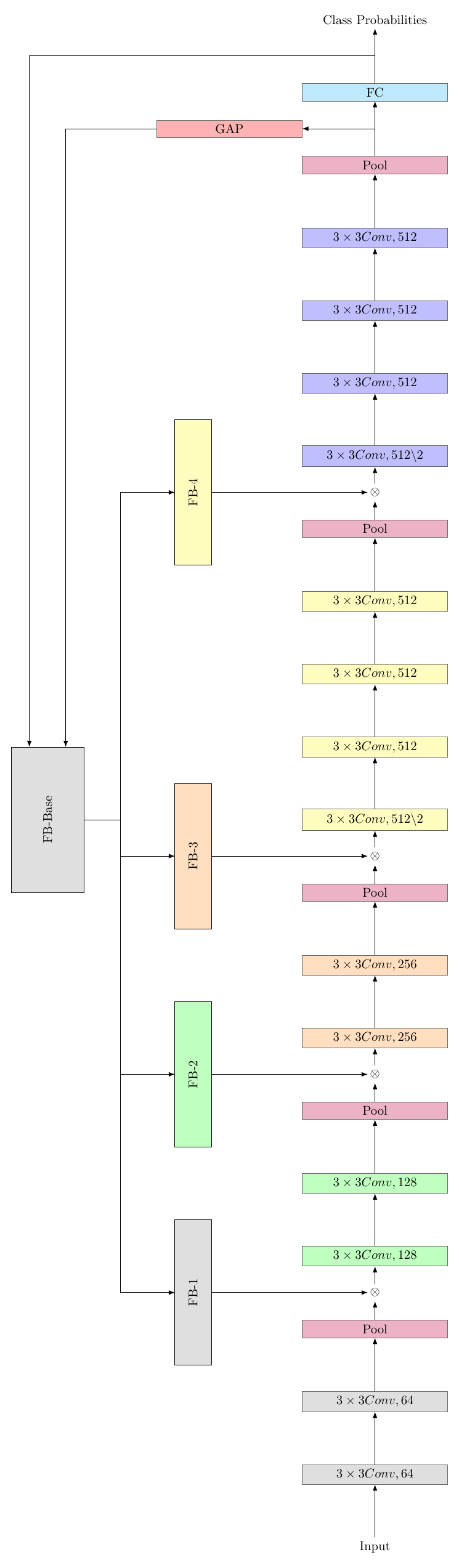}}
    \begin{subfigure}[t]{\wd0}
        \centering
        \usebox0
        \caption{VGG-19 with feedback}
        \label{fig:ff_fb_vgg_nw}
    \end{subfigure}

    \caption{Feedback-augmented CNN architectures: (a) ResNet-18 and (b) VGG-19. Each injects learned binary gating vectors (FB blocks) at multiple stages.}
    \label{fig:fb_arch}
\end{figure}

\subsection{Learning Algorithm}
\label{sec:losses}

The operation of this CNN with feedback is as follows. We present the input image at the input of the CNN. In the first iteration we take all feedback signals to be 1. Thus the first iteration would be the normal computation through a CNN using all the filters. Then we supply the output of last convolutional layer and the final softmax layer of the CNN as input to all the FBGs, which 
give us the binary feedback vectors $m^l(2)$ for iteration~2. Using these we now recompute the output of CNN using eq.(\ref{eqn:ff_fb_output}). 

Thus we get two outputs at the final softmax layer of the CNN. Both would be vectors of (predicted) probabilities of different classes for the input image. Call these two output vectors in the two iterations as $q_1, q_2$. 
At test time, we use $q_2$ as the final output from the CNN. For training the CNN and the FBGs we follow the procedure described below. 

We first learn the CNN weights  using $\mbox{CCE}(q_1, \tilde{y})$ as the loss function, where $\mbox{CCE}$ is the standard cross entropy loss\footnote{The cross entropy loss is $\text{CCE}(t, s) = -\sum_{i=1}^{M} t_i \log(s_i)$.} and $\tilde{y}$ is the class label (a one-hot vector).
%
Note that during this learning of CNN, we are not using the FBGs. 

After 30 epochs of training the CNN, we freeze the weights in the CNN and then learn the weights in the FBGs using $\mbox{CCE}(q_2, \tilde{y})$ as the loss function. In the FBGs we have a binarizer and we need to backpropagate the error through it for learning the weights. Only for the purposes of backpropagation we treat the binarizer as an identity map. (That is, we use the so called straight-through estimator). 

There are two reasons for this learning protocol. The feedback here is intended to select a subset of filters that are appropriate for a given image. The FBG network is to be trained so that it learns to select appropriate filters. For such learning it would be good if the filters in the CNN are stabilized. 
A second reason is that this protocol allows our feedback mechanism to be added to a pre-trained CNN by training only the FBG.  
(In our experiments involving the 1000-class Imagenet data, we download a publicly available CNN for this data set and then train only the FBGs). 

\section{Empirical Results} \label{results}

In this section, we present the results
obtained with our feedback mechanism of image-specific feature selection~(ISFS). 

\subsection{Experimental Setup}\label{sec:setup}

\textbf{Forward Network:} We present results with ResNet-18, ResNet-34 and VGG-19 as the forward network. ResNet-18 comprises 17 convolutional layers organized into five residual blocks. We apply our feedback at the outputs of Blocks 2, 3, and 4, which have 64, 128, and 256 channels.\footnote{The first block in ResNet-18 and ResNet-34 has only one convolutional layer while the others have multiple ones. That is why we chose Blocks 2, 3, and 4 for applying feedback. Output of block 5 contributes input to FBG.} Thus we will have three FBGs. ResNet-34 has the same block structure, with the four residual stages conv2\_x, conv3\_x, conv4\_x and conv5\_x (Blocks 2 to 5) having 3, 4, 6 and 3 basic blocks and 64, 128, 256 and 512 output channels. We apply feedback exactly as in ResNet-18, at the outputs of Blocks 2, 3, and 4, and the output of Block 5 contributes input to the FBGs. Thus ResNet-34 also has three FBGs. VGG-19 has five convolutional blocks, with 2, 2, 4, 4 and 4 convolutional layers and 64, 128, 256, 512 and 512 output channels, respectively. Here feedback is applied at the outputs of Blocks 1 to 4, which is the same as gating the inputs of conv2\_1, conv3\_1, conv4\_1 and conv5\_1, and the output of Block 5 contributes input to the FBGs. Thus we have four FBGs for VGG-19. The feedback configurations of the three networks are summarized in Table~\ref{tab:fb_config}.


\noindent
\textbf{Feedback Generator} (FBG): Each FBG is an MLP with one hidden layer. Since the last convolutional block in all three networks has 512 channels, the dimension of the input layer of FBG is $512 + M$ (where M is the number of classes). The hidden layer has 128 nodes and the input to hidden layer weights are shared by all FBGs. The dimension of the output layer of an FBG is the same as the number of filters in the layer to which this feedback signal is sent. 
We also note here that the number of weights in the FBG is only about 1\% of the number of weights in the ResNet-18.

Figure~\ref{fig:fb_arch} illustrates the complete architecture with ResNet-18 and VGG-19 as the forward CNN. In the figure, the shared part of the FBG is labeled \texttt{FB-base}, while the output layers which are different for different FBGs are labeled \texttt{FB-1}, \texttt{FB-2}, and \texttt{FB-3}.  We do not show a separate figure for ResNet-34 because, as far as the FBGs are concerned, its structure is identical to that of ResNet-18.

\begin{table}[t]
\centering
\caption{Layers receiving feedback in the three forward networks. The number of channels (which is also the dimension of the feedback vector) is given in brackets. The output of Block 5 (512 channels) is the input to the FBGs in all three cases.}
\renewcommand{\arraystretch}{1.25}
\small
\setlength{\tabcolsep}{6pt}
\begin{tabular}{lcc}
\toprule
\textbf{Network} & \textbf{Feedback at outputs of} & \textbf{FBGs} \\
\midrule
ResNet-18 & Blocks 2 (64), 3 (128), 4 (256) & 3 \\
ResNet-34 & Blocks 2 (64), 3 (128), 4 (256) & 3 \\
VGG-19 & Blocks 1 (64), 2 (128), 3 (256), 4 (512) & 4 \\
\bottomrule
\end{tabular}
\label{tab:fb_config}
\end{table}

\noindent
\textbf{Data sets:}
We evaluate our method on both small- and large-scale image classification benchmarks. We use five randomly selected, disjoint 10-class subsets of ImageNet, denoted ImageNet-10(D1) through ImageNet-10(D5), each containing 1,300 training and 100 test images per class. We also evaluate our method on several standard datasets: Caltech-101 (101 classes, 31 to 800 images per class), Caltech-256 (256 classes, 80 to 800 images per class), Tiny ImageNet (200 classes, 500 images per class), Flowers-102 (102 classes, 40 to 250 images per class), ImageNet-32 (1,000 classes, 32 $\times$ 32 pixel images), and the full ImageNet-1K (1,000 classes).

\noindent
We first compare the performance of the CNN with and without feedback. Recall that, for incorporating feedback, we first train the forward CNN alone for 30 epochs. Then we freeze the CNN weights and train only the FBGs.\footnote{Only in case of Imagenet-1000 data set, we use a publicly available CNN model and we do not train the forward CNN}.  For obtaining the performance of the CNN without feedback, we train the CNN for about 30 to 100 epochs till the training loss stabilizes.

\noindent\textbf{Implementation details:} The forward CNN (ResNet-18, ResNet-34 or VGG-19) is trained using the Adam optimizer with a learning rate of $3\times 10^{-4}$, $(\beta_1, \beta_2) = (0.9, 0.999)$, $\epsilon = 10^{-8}$ and a weight decay of $10^{-3}$. The AMSGrad variant is enabled to improve the stability of convergence. We use a cosine annealing learning rate scheduler with $T_{\text{max}} = 50$ epochs to gradually reduce the learning rate. The FBGs are trained using Adam with a learning rate of $10^{-4}$ and the same values of $(\beta_1, \beta_2)$, $\epsilon$ and weight decay, and again with a cosine annealing scheduler with $T_{\text{max}} = 30$ epochs. All experiments were performed on a compute node with 8 NVIDIA Tesla V100-SXM2 GPUs (32\,GB HBM2 each) connected via PCIe Gen3$\times$16, two Intel Xeon Gold 6248 CPUs (20 cores each) and 512\,GB of system RAM. The GPUs have a peak power draw of 300\,W and communicate over high-bandwidth NVLink interconnects.

\subsection{Prediction Accuracy of the CNN with feedback}

 The classification accuracy of the trained networks, with and without feedback, is shown in Table~\ref{tab:res_fil_con} for ResNet-18, ResNet-34 and VGG-19.
The results shown in the table are averages (with standard deviation) over ten repetitions.  As can be seen from the table, across all the different data sets and for all three forward networks, feedback improves the accuracy.

\begin{table}[t]
\centering
\caption{Predictive accuracy (\textbf{mean} $\pm$ \textbf{std}) of ResNet-18, ResNet-34 and VGG-19 with and without feedback}
\renewcommand{\arraystretch}{1.25}
\footnotesize
\setlength{\tabcolsep}{3pt}
\fitbox{%
\begin{tabular}{lcccccc}
\toprule
 & \multicolumn{2}{c}{\textbf{ResNet-18}} & \multicolumn{2}{c}{\textbf{ResNet-34}} & \multicolumn{2}{c}{\textbf{VGG-19}} \\
\cmidrule(lr){2-3}\cmidrule(lr){4-5}\cmidrule(lr){6-7}
\textbf{Dataset} & \textbf{Without ISFS} & \textbf{With ISFS} & \textbf{Without ISFS} & \textbf{With ISFS} & \textbf{Without ISFS} & \textbf{With ISFS} \\
\midrule
ImageNet-10 (D1) & 0.912 $\pm$ 0.005 & 0.942 $\pm$ 0.003 & 0.920 $\pm$ 0.007 & 0.943 $\pm$ 0.008 & 0.900 $\pm$ 0.010 & 0.925 $\pm$ 0.001 \\
ImageNet-10 (D2) & 0.940 $\pm$ 0.005 & 0.968 $\pm$ 0.004 & 0.943 $\pm$ 0.004 & 0.972 $\pm$ 0.009 & 0.926 $\pm$ 0.012 & 0.951 $\pm$ 0.005 \\
ImageNet-10 (D3) & 0.895 $\pm$ 0.007 & 0.932 $\pm$ 0.004 & 0.911 $\pm$ 0.005 & 0.928 $\pm$ 0.003 & 0.905 $\pm$ 0.007 & 0.927 $\pm$ 0.002 \\
ImageNet-10 (D4) & 0.885 $\pm$ 0.007 & 0.916 $\pm$ 0.005 & 0.885 $\pm$ 0.005 & 0.918 $\pm$ 0.006 & 0.874 $\pm$ 0.005 & 0.891 $\pm$ 0.005 \\
ImageNet-10 (D5) & 0.949 $\pm$ 0.002 & 0.975 $\pm$ 0.003 & 0.944 $\pm$ 0.004 & 0.968 $\pm$ 0.008 & 0.921 $\pm$ 0.010 & 0.942 $\pm$ 0.012 \\
Caltech-101 & 0.885 $\pm$ 0.010 & 0.902 $\pm$ 0.008 & 0.902 $\pm$ 0.021 & 0.916 $\pm$ 0.005 & 0.850 $\pm$ 0.003 & 0.859 $\pm$ 0.002 \\
Caltech-256 & 0.674 $\pm$ 0.007 & 0.695 $\pm$ 0.007 & 0.693 $\pm$ 0.001 & 0.718 $\pm$ 0.007 & 0.634 $\pm$ 0.006 & 0.642 $\pm$ 0.003 \\
Flowers-102 & 0.938 $\pm$ 0.013 & 0.958 $\pm$ 0.003 & 0.958 $\pm$ 0.009 & 0.970 $\pm$ 0.006 & 0.890 $\pm$ 0.003 & 0.905 $\pm$ 0.006 \\
Tiny ImageNet & 0.720 $\pm$ 0.007 & 0.734 $\pm$ 0.008 & 0.710 $\pm$ 0.005 & 0.732 $\pm$ 0.006 & 0.680 $\pm$ 0.009 & 0.685 $\pm$ 0.002 \\
ImageNet-32 & 0.550 $\pm$ 0.003 & 0.572 $\pm$ 0.003 & 0.582 $\pm$ 0.003 & 0.604 $\pm$ 0.002 & 0.441 $\pm$ 0.002 & 0.459 $\pm$ 0.002 \\
ImageNet-1K & 0.673 & 0.685 & 0.725 & 0.731 & 0.69 & 0.701 \\
\bottomrule
\end{tabular}}
\label{tab:res_fil_con}
\end{table}

\begin{table}[t]
\centering
\caption{Expected Calibration Error (\textbf{mean} $\pm$ \textbf{std}) of ResNet-18, ResNet-34 and VGG-19 with and without feedback}
\renewcommand{\arraystretch}{1.25}
\footnotesize
\setlength{\tabcolsep}{3pt}
\fitbox{%
\begin{tabular}{lcccccc}
\toprule
 & \multicolumn{2}{c}{\textbf{ResNet-18}} & \multicolumn{2}{c}{\textbf{ResNet-34}} & \multicolumn{2}{c}{\textbf{VGG-19}} \\
\cmidrule(lr){2-3}\cmidrule(lr){4-5}\cmidrule(lr){6-7}
\textbf{Dataset} & \textbf{Without ISFS} & \textbf{With ISFS} & \textbf{Without ISFS} & \textbf{With ISFS} & \textbf{Without ISFS} & \textbf{With ISFS} \\
\midrule
ImageNet-10 (D1) & 0.028 $\pm$ 0.006 & 0.005 $\pm$ 0.0008 & 0.025 $\pm$ 0.011 & 0.007 $\pm$ 0.002 & 0.039 $\pm$ 0.005 & 0.016 $\pm$ 0.008 \\
ImageNet-10 (D2) & 0.017 $\pm$ 0.007 & 0.002 $\pm$ 0.0007 & 0.023 $\pm$ 0.005 & 0.006 $\pm$ 0.004 & 0.058 $\pm$ 0.012 & 0.033 $\pm$ 0.007 \\
ImageNet-10 (D3) & 0.034 $\pm$ 0.011 & 0.003 $\pm$ 0.0008 & 0.027 $\pm$ 0.005 & 0.005 $\pm$ 0.0006 & 0.040 $\pm$ 0.005 & 0.010 $\pm$ 0.004 \\
ImageNet-10 (D4) & 0.032 $\pm$ 0.008 & 0.005 $\pm$ 0.0011 & 0.032 $\pm$ 0.005 & 0.006 $\pm$ 0.0005 & 0.050 $\pm$ 0.017 & 0.016 $\pm$ 0.009 \\
ImageNet-10 (D5) & 0.015 $\pm$ 0.004 & 0.004 $\pm$ 0.0019 & 0.016 $\pm$ 0.004 & 0.005 $\pm$ 0.0002 & 0.026 $\pm$ 0.008 & 0.017 $\pm$ 0.009 \\
Caltech-101 & 0.057 $\pm$ 0.016 & 0.005 $\pm$ 0.005 & 0.065 $\pm$ 0.002 & 0.003 $\pm$ 0.002 & 0.073 $\pm$ 0.006 & 0.004 $\pm$ 0.002 \\
Caltech-256 & 0.121 $\pm$ 0.027 & 0.022 $\pm$ 0.002 & 0.045 $\pm$ 0.005 & 0.005 $\pm$ 0.008 & 0.056 $\pm$ 0.004 & 0.005 $\pm$ 0.001 \\
Flowers-102 & 0.051 $\pm$ 0.007 & 0.005 $\pm$ 0.002 & 0.033 $\pm$ 0.015 & 0.006 $\pm$ 0.005 & 0.062 $\pm$ 0.003 & 0.012 $\pm$ 0.010 \\
Tiny ImageNet & 0.164 $\pm$ 0.013 & 0.07 $\pm$ 0.002 & 0.172 $\pm$ 0.012 & 0.092 $\pm$ 0.004 & 0.235 $\pm$ 0.013 & 0.150 $\pm$ 0.021 \\
ImageNet-32 & 0.071 $\pm$ 0.004 & 0.015 $\pm$ 0.001 & 0.092 $\pm$ 0.005 & 0.063 $\pm$ 0.004 & 0.096 $\pm$ 0.004 & 0.061 $\pm$ 0.001 \\
ImageNet-1K & 0.0377 & 0.0214 & 0.0438 & 0.0328 & 0.124 & 0.091 \\
\bottomrule
\end{tabular}}
\label{tab:ece_imagenet_10}
\end{table}

\subsection{Calibration Error and Reliability Diagrams}
In addition to percentage accuracy, 
reliability diagrams and confidence errors are tools for evaluating probabilistic classification  models~\cite{guo2017calibration}.

\textit{Expected Calibration Error} (ECE) evaluates how well a classifier's predicted confidence aligns with true accuracy. For a sample \(i\), let
$p_i = \max_s \hat{p}_i^s$, 
where \(\hat{p}_i^s\) is the predicted probability for class \(s\). Samples are grouped into bins \(B_j\), $j=1, \cdots, J$, such that sample $i$ is in $B_j$ if $p_i \in (\frac{j-1}{J}, \; \frac{j}{J}]$.  
Average accuracy and confidence of $B_j$ are calculated as
\[
\text{acc}(B_j) = \frac{1}{|B_j|} \sum_{i \in B_j} \mathbbm{1}_{\hat{y}_i = y_i}, \quad
\text{conf}(B_j) = \frac{1}{|B_j|} \sum_{i \in B_j} p_i
\]
where \(\hat{y}_i\) and \(y_i\) are the predicted and true labels respectively, and $|B_j|$ is the cardinality of bin $B_j$. If a bin $B_j$ is empty, we take $\text{acc}(B_j) = \text{conf}(B_j) = 0$.   The ECE is defined by
\[
\text{ECE} = \sum_{j=1}^J \frac{|B_j|}{N} \; \left| \text{acc}(B_j) - \text{conf}(B_j) \right|,
\]
where \(N\) is the number of samples. Lower ECE implies better calibration. Ideally we want $\text{acc}(B_j) \approx \text{conf}(B_j), \; \forall j$.

\textit{Reliability diagram} visually represents this relationship by plotting $\text{acc}(B_j)$  against  $\text{conf}(B_j)$ for all bins. Perfect calibration corresponds to the diagonal line $\text{acc}(B_j) = \text{conf}(B_j)$. Deviations from the diagonal indicate overconfidence or underconfidence. These metrics enable a rigorous assessment of model reliability. 

Table~\ref{tab:ece_imagenet_10}
 shows the ECE without and with feedback for the three forward networks. As we can see there is a significant reduction in the ECE when we use feedback, for all the data sets and all the networks. (We have taken $J=10$).

\begin{figure}[]
    \centering
    \setlength{\rdCol}{\dimexpr(\linewidth-\rdLab)/2\relax}

    \noindent\hspace{\rdLab}%
    \makebox[\rdCol][c]{\textbf{Without feedback}}%
    \makebox[\rdCol][c]{\textbf{With feedback}}\par
    \vspace{1mm}\hrule height 0.4pt\vspace{2mm}

    \rdrow{Flowers-102}{ResNet-18}
          {\includegraphics[width=0.94\rdCol,height=0.97\rdImgH,keepaspectratio]{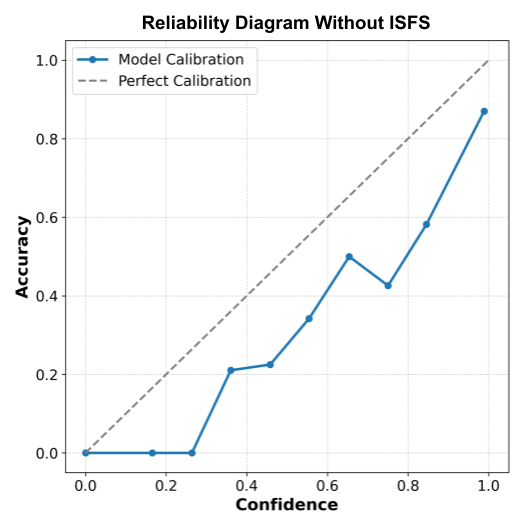}}
          {\includegraphics[width=0.94\rdCol,height=0.97\rdImgH,keepaspectratio]{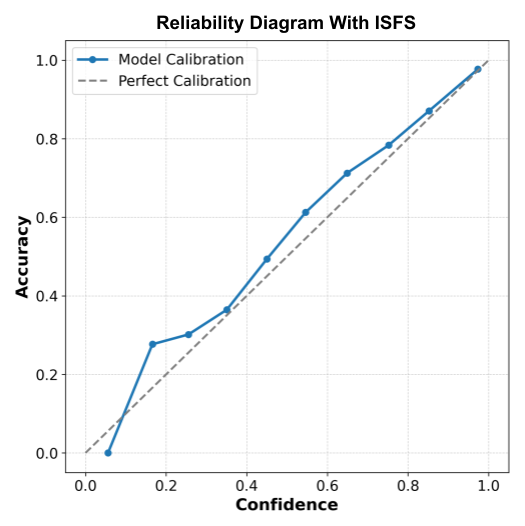}}
    \rdrow{Tiny ImageNet}{VGG-19}
          {\includegraphics[width=0.94\rdCol,height=0.97\rdImgH,keepaspectratio]{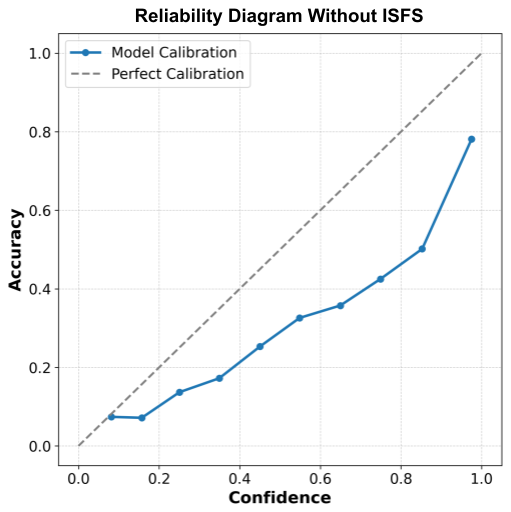}}
          {\includegraphics[width=0.94\rdCol,height=0.97\rdImgH,keepaspectratio]{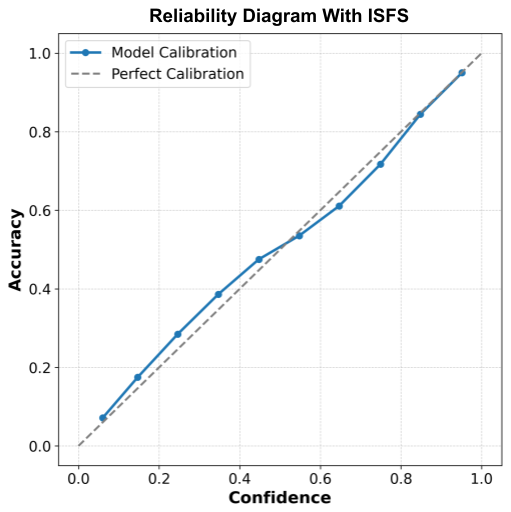}}
    \rdrow{ImageNet-10 (D5)}{ResNet-34}
          {\includegraphics[width=0.94\rdCol,height=0.97\rdImgH,keepaspectratio]{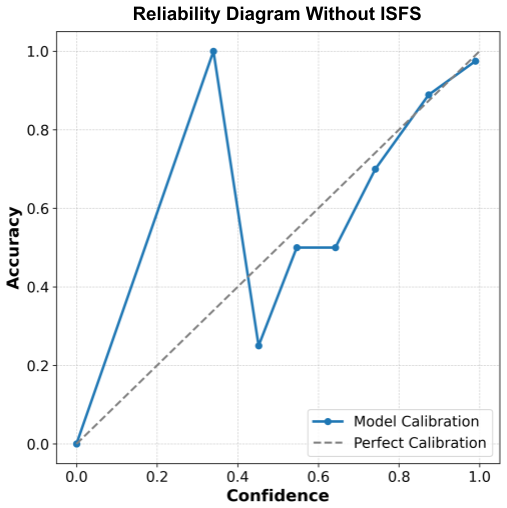}}
          {\includegraphics[width=0.94\rdCol,height=0.97\rdImgH,keepaspectratio]{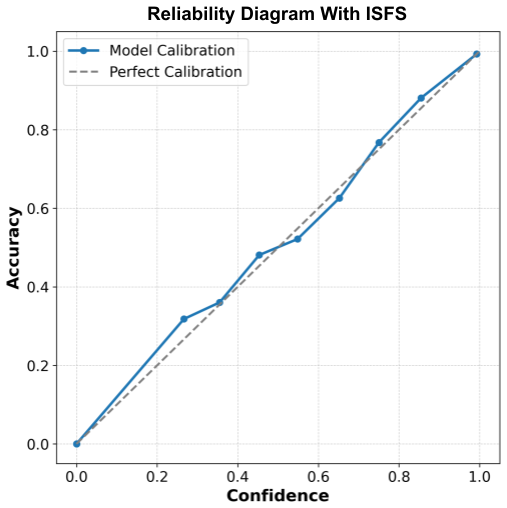}}
    \rdrow{ImageNet-10 (D5)}{ResNet-18}
          {\includegraphics[width=0.94\rdCol,height=0.97\rdImgH,keepaspectratio]{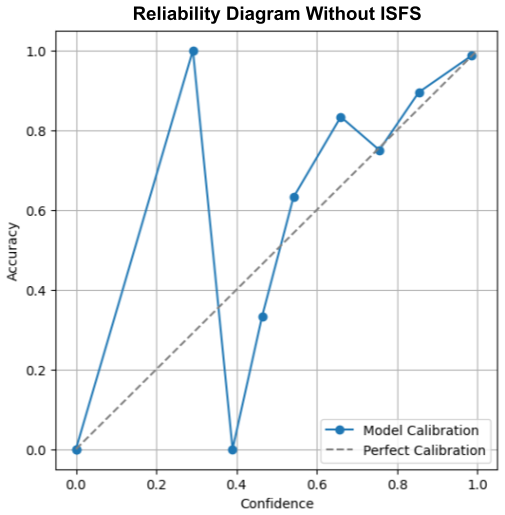}}
          {\includegraphics[width=0.94\rdCol,height=0.97\rdImgH,keepaspectratio]{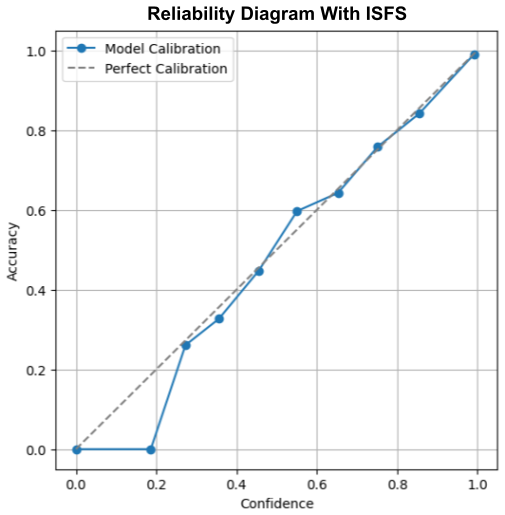}}

    \vspace{-1mm}\hrule height 0.4pt\vspace{2mm}
    \caption{Reliability diagrams without feedback (left column) and with feedback (right column). Rows, top to bottom: Flowers-102 with ResNet-18, Tiny ImageNet with VGG-19, ImageNet-10 (D5) with ResNet-34, and ImageNet-10 (D5) with ResNet-18.}
    \label{fig:combined_reliability_diagrams}
\end{figure}

Figure~\ref{fig:combined_reliability_diagrams} presents reliability diagrams for Flowers-102, Tiny ImageNet, and ImageNet-10 (D5) using ResNet-18, ResNet-34, and VGG-19. In every case, the model with feedback lies closer to the diagonal than the model without feedback, indicating that it is better calibrated. These results show that our feedback mechanism improves not only accuracy but also the reliability of the predicted confidence scores.

\begin{table}[t]
\centering
\caption{Effect of temperature scaling (TS) on the calibration of the
feed-forward (FF) model and ISFS for Flowers-102. Lower values are better for ECE, NLL,
and Brier score. Temperature $T$ is fitted on the validation set.}
\label{tab:temperature_scaling}
\small
\setlength{\tabcolsep}{6pt}
\begin{tabular}{lccccc}
\toprule
\textbf{Method} & \textbf{Acc.} & \textbf{ECE} & \textbf{NLL} &
\textbf{Brier} & $\mathbf{T}$ \\
\midrule
FF       & 0.938 & 0.051 & 0.2380 & 0.1021 & 1.0000 \\
FF+TS    & 0.938 & 0.043 & 0.2215 & 0.0973 & 1.2843 \\
ISFS     & 0.958 & 0.005 & 0.1912 & 0.0831 & 1.0000 \\
ISFS+TS  & 0.958 & 0.0038 & 0.1879 &
0.0819 & 1.1052 \\
\bottomrule
\end{tabular}
\end{table}

\textit{Effect of temperature scaling:}
We further evaluate the calibration of ISFS using temperature scaling (TS), independently fitted on the validation set for the feed-forward (FF) model and ISFS. The results are reported in Table~\ref{tab:temperature_scaling}. Temperature scaling improves the calibration metrics for both models while, as expected, leaving their classification accuracies unchanged. ISFS exhibits consistently lower ECE, NLL, and Brier scores than FF both before and after temperature scaling. Notably, ISFS without temperature scaling also achieves better calibration than the temperature-scaled FF model across all three metrics. After temperature scaling, ISFS continues to provide the best overall calibration. These observations indicate that the calibration improvement obtained with ISFS is not merely due to a global confidence mismatch and persists even after standard post-hoc calibration.

\subsection{Comparison with Existing Methods}
\label{sec:comparison}

We compare ISFS with several representative methods discussed in
Section~\ref{section_2}. These include feedback and recurrent CNN
architectures~\cite{konkle2023cognitive,lindsay2022bio,
nayebi2022recurrent,li2018learning,yan2019recurrent}, as well as
more recent approaches such as FAL-CNN~\cite{broad2024object},
RecycleNet~\cite{kohler2024recyclenet}, and
OverLoCK~\cite{lou2025overlock}. We also consider methods based on
feature attention and modulation, namely SE~\cite{hu2018squeeze}
and CBAM~\cite{woo2018cbam}, and methods employing input-dependent
feature selection, including GaterNet~\cite{chen2019you},
Feature Boosting and Suppression~\cite{gao2019dynamic},
Channel Gating~\cite{hua2019channel}, conditional channel gating
with batch-shaping~\cite{bejnordi2020batch}, and CNN
Mixture-of-Depths~\cite{cakaj2024cnn}. Dynamic
Convolution~\cite{chen2020dynamic} is included as a representative
method for input-dependent adaptation of convolutional kernels.
Together, these methods provide a broad comparison of different
mechanisms for feedback, feature modulation, and image-dependent
feature selection in CNNs.

The above methods were originally proposed using different forward
architectures. We first evaluated them using their respective original
architectures.  
We additionally implemented their mechanisms
using ResNet-18 as a common forward CNN and evaluated all methods
under the same experimental protocol. 
We found that the ResNet-18 implementations provide improved
performance over their corresponding original architectures. Hence we use the common ResNet-18 architecture for the comparison in Table~\ref{tab:comparison}. The results obtained with their original architectures are given at the end of this subsection. 
Additionally, we feel the common-backbone evaluation provides stronger
comparison of the competing methods since it maintains a
uniform forward architecture. This allows the effectiveness of
the different feedback, attention, and feature-selection
mechanisms to be assessed under comparable experimental conditions.

Table~\ref{tab:comparison} presents the classification accuracies
obtained by the different methods. Here, ResNet-18 denotes the
standard feed-forward CNN without any additional feedback or
feature-modulation mechanism. ISFS achieves the highest accuracy on seven of the nine datasets and the second-highest accuracy on ImageNet-10 (D4) and Caltech-101, where its performance is close to that of the best-performing method. The improvement over the feed-forward ResNet-18 is observed consistently across all nine datasets.
Several competing methods also improve upon the feed-forward
baseline, indicating the usefulness of modifying intermediate
representations through feedback or input-dependent feature
modulation. However, ISFS provides consistent improvements across all the data sets, and the largest improvement on seven of the nine.

We also compare the calibration of the different methods using
the expected calibration error (ECE). Across the evaluated
datasets, the competing methods have ECE values ranging from
$0.034$ to $0.42$, whereas ISFS consistently achieves lower ECE.
Thus, the improvements obtained using ISFS are reflected not
only in classification accuracy but also in the calibration
of the resulting predictions. 


For completeness, we also give the results obtained when each method is run with the architecture and code of the respective paper on the data sets considered here. Tables~\ref{tab:compare-as-in-papers} and~\ref{tab:compare-as-in-papers_ece} show the accuracies and the ECE, respectively. The accuracies of the competing methods are now lower than those in Table~\ref{tab:comparison}, and ISFS is better than all of them on every data set, both in accuracy and in ECE. This is why we use the ResNet-18 implementations for the main comparison. SE and CBAM are not included in Table~\ref{tab:compare-as-in-papers} because there is no alternate implementation for these two methods.

\begin{table}[t]
\centering
\caption{Comparison of the predictive accuracy of different methods.
The best accuracy in each column is shown in bold, and the second-best
accuracy is underlined.}
\label{tab:comparison}
\footnotesize
\renewcommand{\arraystretch}{1.12}
\setlength{\tabcolsep}{2.5pt}
\fitbox{%
\begin{tabular}{lccccccccc}
\toprule
Method & \begin{tabular}[c]{@{}c@{}}I-10\\(D1)\end{tabular} & \begin{tabular}[c]{@{}c@{}}I-10\\(D2)\end{tabular} & \begin{tabular}[c]{@{}c@{}}I-10\\(D3)\end{tabular} & \begin{tabular}[c]{@{}c@{}}I-10\\(D4)\end{tabular} & \begin{tabular}[c]{@{}c@{}}I-10\\(D5)\end{tabular} & \begin{tabular}[c]{@{}c@{}}Caltech\\101\end{tabular} & \begin{tabular}[c]{@{}c@{}}Flowers\\102\end{tabular} & \begin{tabular}[c]{@{}c@{}}Caltech\\256\end{tabular} & \begin{tabular}[c]{@{}c@{}}Tiny\\ImageNet\end{tabular} \\
\midrule
\multicolumn{10}{l}{\textit{Feedback and Recurrent Methods}} \\
\addlinespace[2pt]
LRMF~\cite{konkle2023cognitive} & 0.932 & 0.954 & 0.923 & 0.902 & \underline{0.969} & 0.894 & 0.946 & \underline{0.688} & 0.722 \\
RCPS~\cite{nayebi2022recurrent} & 0.925 & \underline{0.956} & 0.911 & 0.895 & 0.957 & 0.890 & 0.939 & 0.678 & 0.724 \\
FFFB~\cite{lindsay2022bio} & 0.914 & 0.948 & 0.918 & 0.886 & 0.952 & 0.892 & 0.940 & 0.681 & 0.725 \\
RFIF~\cite{yan2019recurrent} & 0.923 & 0.953 & 0.920 & 0.892 & 0.949 & 0.895 & 0.941 & 0.682 & 0.721 \\
LWR~\cite{li2018learning} & 0.895 & 0.918 & 0.872 & 0.866 & 0.918 & 0.899 & 0.932 & 0.670 & 0.685 \\
FAL-CNN~\cite{broad2024object} & 0.921 & 0.952 & 0.919 & \textbf{0.918} & 0.958 & \textbf{0.904} & 0.943 & 0.682 & 0.725 \\
RecycleNet~\cite{kohler2024recyclenet} & 0.924 & 0.949 & 0.923 & 0.909 & 0.957 & \underline{0.902} & 0.946 & 0.683 & 0.723 \\
OverLoCK~\cite{lou2025overlock} & 0.924 & 0.945 & \underline{0.925} & 0.910 & 0.959 & 0.896 & 0.939 & 0.685 & 0.724 \\
\midrule
\multicolumn{10}{l}{\textit{Attention and Feature Modulation}} \\
\addlinespace[2pt]
SE~\cite{hu2018squeeze} & 0.928 & 0.953 & 0.914 & 0.905 & 0.953 & 0.895 & 0.945 & 0.682 & 0.724 \\
CBAM~\cite{woo2018cbam} & 0.925 & \underline{0.956} & 0.917 & 0.907 & 0.951 & 0.895 & \underline{0.956} & 0.685 & \underline{0.728} \\
\midrule
\multicolumn{10}{l}{\textit{Input-Dependent Feature Selection}} \\
\addlinespace[2pt]
GaterNet~\cite{chen2019you} & \underline{0.935} & 0.955 & 0.923 & 0.905 & 0.958 & \textbf{0.904} & 0.954 & 0.687 & 0.725 \\
FBS~\cite{gao2019dynamic} & 0.932 & 0.953 & 0.921 & 0.904 & 0.956 & 0.898 & 0.953 & 0.684 & 0.724 \\
Channel Gating~\cite{hua2019channel} & 0.932 & 0.951 & 0.919 & 0.903 & 0.954 & 0.897 & 0.952 & 0.684 & 0.724 \\
Batch-Shaping~\cite{bejnordi2020batch} & \underline{0.935} & 0.954 & 0.920 & 0.904 & 0.953 & 0.898 & 0.951 & 0.682 & 0.722 \\
CNN Mixture-of-Depths~\cite{cakaj2024cnn} & 0.929 & 0.952 & 0.919 & 0.905 & 0.956 & 0.897 & 0.950 & 0.683 & 0.725 \\
\midrule
\multicolumn{10}{l}{\textit{Dynamic Convolution}} \\
\addlinespace[2pt]
Dynamic Convolution~\cite{chen2020dynamic} & 0.926 & 0.951 & 0.918 & 0.903 & 0.953 & 0.901 & 0.949 & 0.683 & 0.725 \\
\midrule
\multicolumn{10}{l}{\textit{Baseline and Proposed Method}} \\
\addlinespace[2pt]
ResNet-18 & 0.912 & 0.940 & 0.895 & 0.885 & 0.949 & 0.885 & 0.938 & 0.674 & 0.720 \\
ISFS (Ours) & \textbf{0.942} & \textbf{0.968} & \textbf{0.932} & \underline{0.916} & \textbf{0.975} & \underline{0.902} & \textbf{0.958} & \textbf{0.695} & \textbf{0.734} \\
\bottomrule
\end{tabular}}
\end{table}

\begin{table}[t]
\centering
\caption{Comparison of the accuracy of different feedback-based CNN models across different datasets. Each model is implemented as per the design in its respective paper. The best accuracy in each column is shown in bold and the second-best is underlined.}
\label{tab:compare-as-in-papers}
\footnotesize
\renewcommand{\arraystretch}{1.12}
\setlength{\tabcolsep}{2.5pt}
\fitbox{%
\begin{tabular}{lccccccccc}
\toprule
Method & \begin{tabular}[c]{@{}c@{}}I-10\\(D1)\end{tabular} & \begin{tabular}[c]{@{}c@{}}I-10\\(D2)\end{tabular} & \begin{tabular}[c]{@{}c@{}}I-10\\(D3)\end{tabular} & \begin{tabular}[c]{@{}c@{}}I-10\\(D4)\end{tabular} & \begin{tabular}[c]{@{}c@{}}I-10\\(D5)\end{tabular} & \begin{tabular}[c]{@{}c@{}}Caltech\\101\end{tabular} & \begin{tabular}[c]{@{}c@{}}Flowers\\102\end{tabular} & \begin{tabular}[c]{@{}c@{}}Caltech\\256\end{tabular} & \begin{tabular}[c]{@{}c@{}}Tiny\\ImageNet\end{tabular} \\
LRMF~\cite{konkle2023cognitive} & 0.834 & 0.880 & 0.818 & 0.784 & 0.864 & 0.796 & 0.848 & 0.602 & 0.612 \\
RCPS~\cite{nayebi2022recurrent} & \underline{0.918} & 0.942 & 0.903 & \underline{0.894} & 0.938 & \underline{0.872} & \underline{0.925} & 0.651 & \underline{0.705} \\
FFFB~\cite{lindsay2022bio} & 0.770 & 0.820 & 0.786 & 0.712 & 0.826 & 0.761 & 0.801 & 0.598 & 0.553 \\
RFIF~\cite{yan2019recurrent} & 0.915 & \underline{0.943} & \underline{0.906} & 0.883 & \underline{0.948} & 0.863 & 0.922 & \underline{0.662} & 0.698 \\
LWR~\cite{li2018learning} & 0.868 & 0.866 & 0.875 & 0.863 & 0.874 & 0.811 & 0.873 & 0.605 & 0.588 \\
\midrule
ISFS (Ours) & \textbf{0.942} & \textbf{0.968} & \textbf{0.932} & \textbf{0.916} & \textbf{0.975} & \textbf{0.902} & \textbf{0.958} & \textbf{0.695} & \textbf{0.734} \\
\bottomrule
\end{tabular}}
\end{table}

\begin{table}[t]
\centering
\caption{Comparison of the ECE of different feedback-based CNN models across different datasets. Each model is implemented as per the design in its respective paper. The lowest ECE in each column is shown in bold and the second-lowest is underlined.}
\label{tab:compare-as-in-papers_ece}
\footnotesize
\renewcommand{\arraystretch}{1.12}
\setlength{\tabcolsep}{2.5pt}
\fitbox{%
\begin{tabular}{lccccccccc}
\toprule
Method & \begin{tabular}[c]{@{}c@{}}I-10\\(D1)\end{tabular} & \begin{tabular}[c]{@{}c@{}}I-10\\(D2)\end{tabular} & \begin{tabular}[c]{@{}c@{}}I-10\\(D3)\end{tabular} & \begin{tabular}[c]{@{}c@{}}I-10\\(D4)\end{tabular} & \begin{tabular}[c]{@{}c@{}}I-10\\(D5)\end{tabular} & \begin{tabular}[c]{@{}c@{}}Caltech\\101\end{tabular} & \begin{tabular}[c]{@{}c@{}}Flowers\\102\end{tabular} & \begin{tabular}[c]{@{}c@{}}Caltech\\256\end{tabular} & \begin{tabular}[c]{@{}c@{}}Tiny\\ImageNet\end{tabular} \\
LRMF~\cite{konkle2023cognitive} & 0.0419 & 0.0273 & 0.0193 & 0.0378 & 0.0227 & 0.0271 & 0.0265 & \underline{0.115} & \underline{0.102} \\
RCPS~\cite{nayebi2022recurrent} & \underline{0.0264} & \underline{0.0259} & 0.0216 & 0.0276 & \underline{0.0143} & \underline{0.0227} & 0.0253 & 0.173 & 0.124 \\
FFFB~\cite{lindsay2022bio} & 0.0327 & 0.0540 & 0.0343 & 0.0431 & 0.0342 & 0.0342 & 0.0226 & 0.162 & 0.115 \\
RFIF~\cite{yan2019recurrent} & 0.0535 & 0.0845 & \underline{0.0181} & \underline{0.0103} & 0.0395 & 0.0315 & 0.0351 & 0.148 & 0.125 \\
LWR~\cite{li2018learning} & 0.0328 & 0.0341 & 0.0353 & 0.0291 & 0.0264 & 0.0275 & \underline{0.0195} & 0.126 & 0.172 \\
SE~\cite{hu2018squeeze} & 0.0315 & 0.0294 & 0.0411 & 0.0284 & 0.0319 & 0.0327 & 0.0268 & 0.149 & 0.153 \\
CBAM~\cite{woo2018cbam} & 0.0324 & 0.0351 & 0.0296 & 0.0331 & 0.0352 & 0.0297 & 0.0294 & 0.167 & 0.162 \\
GaterNet~\cite{chen2019you} & 0.0341 & 0.0527 & 0.0352 & 0.0314 & 0.0421 & 0.0423 & 0.0327 & 0.152 & 0.165 \\
\midrule
ISFS (Ours) & \textbf{0.005} & \textbf{0.002} & \textbf{0.003} & \textbf{0.005} & \textbf{0.004} & \textbf{0.005} & \textbf{0.005} & \textbf{0.022} & \textbf{0.07} \\
\bottomrule
\end{tabular}}
\end{table}

\subsection{Inference overhead.}\label{sec:overhead}
Our method introduces a modest inference overhead compared with other feedback-based approaches. With a ResNet-18 backbone and $224\times224$ inputs, ISFS adds only $124{,}736$ parameters and requires $7.254$ GFLOPs per image, corresponding to an additional $3.627$ GFLOPs over the feed-forward (FF) baseline. The total inference latency is $0.492$ ms/image, with an additional latency of only $0.261$ ms/image relative to FF. Notably, ISFS achieves the lowest latency overhead among the evaluated feedback methods. Thus, although ISFS requires a second forward pass to enable top-down image-specific feature selection, the resulting runtime and computational overhead remain competitive with existing feedback-based approaches.

 \subsection{Feedback-guided Salience Analysis}
\begin{figure}[p]
  \centering
  \includegraphics[width=0.92\linewidth,height=0.175\textheight,keepaspectratio]{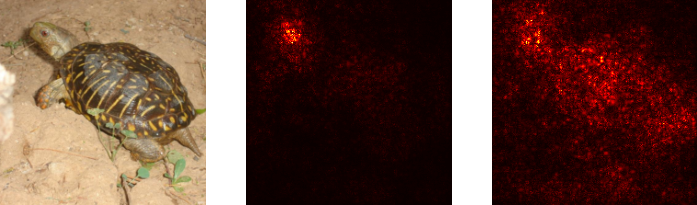}\par\vspace{3pt}
  \includegraphics[width=0.92\linewidth,height=0.175\textheight,keepaspectratio]{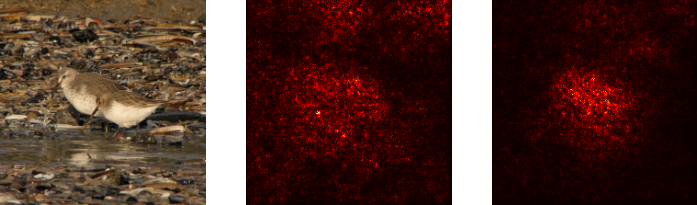}\par\vspace{3pt}
  \includegraphics[width=0.92\linewidth,height=0.175\textheight,keepaspectratio]{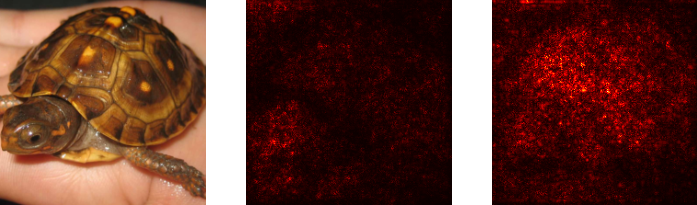}\par\vspace{3pt}
  \includegraphics[width=0.92\linewidth,height=0.175\textheight,keepaspectratio]{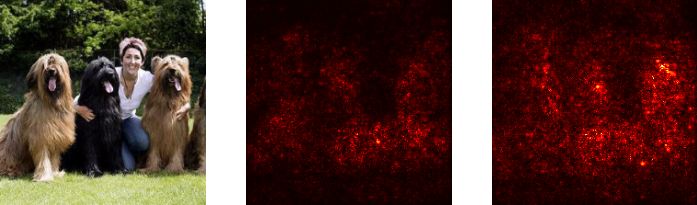}\par\vspace{3pt}
  \includegraphics[width=0.92\linewidth,height=0.175\textheight,keepaspectratio]{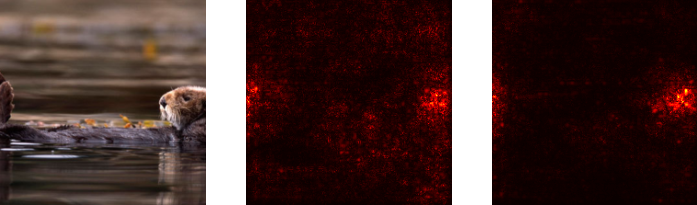}\par\vspace{3pt}

  \caption{Saliency maps on ImageNet-10 subsets using ResNet-18. Each row shows (left to right) the original image, the saliency map without feedback, and the feedback-filtered saliency map.}
  \label{fig:saliency_comparison}
\end{figure}

 Saliency analysis computes a pixel-wise importance map (as a heat map) by taking the magnitude of the  gradient 
 \(\bigl|\nabla_{\mathbf x}s_c(\mathbf x)\bigr|\), where $\mathbf{x}$ is the input image tensor, and $s_c(\mathbf{x})$ the model's output score for class $c$. 
 Such maps help verify that decisions rest on semantically meaningful features rather than spurious cues. In Figure~\ref{fig:saliency_comparison} compares saliency maps obtained with and without feedback on ImageNet-10 subsets using ResNet-18. For the feedback-filtered maps, gradients are propagated only through the filters selected by the feedback signal. As a result, the saliency concentrates on the more informative regions of the object, and the maps are sharper and more focused on its core parts than those obtained without feedback. This behavior is consistent across all the examples shown.

\subsection{Image Specificity of the Feedback}\label{bv_analysis}

\begin{figure}[t]
    \centering
    \includegraphics[width=\linewidth]{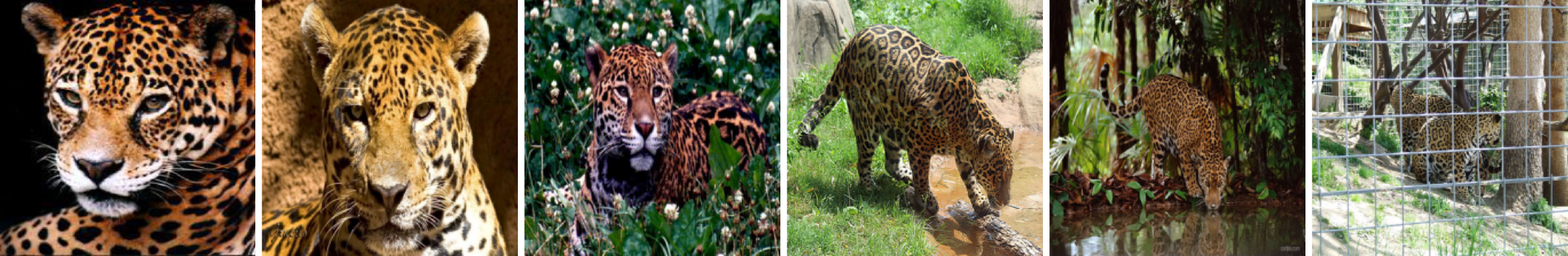}
    \caption{Images from the Jaguar class, arranged in increasing Hamming distance of their feedback vectors from that of the left-most image. The Hamming distances (from the left-most image) for the five images are 2, 14, 26, 35, 42. 
 }
    \label{fig:hamming_horizontal_collage}
\end{figure}

\begin{table}[t]
\centering
\caption{Number of distinct binary feedback vectors generated at different blocks for different classes of Imagenet-10 data sets, with ResNet-18 (D1 and D2), ResNet-34 (D3) and VGG-19 (D4) as the forward network}
\renewcommand{\arraystretch}{1.3}
\footnotesize
\setlength{\tabcolsep}{2.5pt}
\fitbox{%
\begin{tabular}{ccccccccccccc}
\toprule
Network & Block & C-0 & C-1 & C-2 & C-3 & C-4 & C-5 & C-6 & C-7 & C-8 & C-9 & Overall \\
\midrule
\multirow{3}{*}{\begin{tabular}[c]{@{}c@{}}ResNet-18\\(D1)\end{tabular}} & Block-2 & 136 & 259 & 129 & 120 & 221 & 305 & 184 & 221 & 231 & 130 & 1368 \\
\cmidrule(lr){2-13}
 & Block-3 & 949 & 1096 & 632 & 729 & 780 & 749 & 955 & 970 & 712 & 762 & 8285 \\
\cmidrule(lr){2-13}
 & Block-4 & 1248 & 1281 & 1224 & 1206 & 1271 & 1236 & 1265 & 1175 & 1224 & 1222 & 12270 \\
\midrule
\multirow{3}{*}{\begin{tabular}[c]{@{}c@{}}ResNet-18\\(D2)\end{tabular}} & Block-2 & 219 & 89 & 294 & 221 & 126 & 105 & 210 & 399 & 177 & 243 & 1567 \\
\cmidrule(lr){2-13}
 & Block-3 & 924 & 589 & 919 & 745 & 767 & 644 & 1043 & 631 & 798 & 839 & 7813 \\
\cmidrule(lr){2-13}
 & Block-4 & 1268 & 1235 & 1257 & 1269 & 1261 & 1166 & 1297 & 1263 & 1201 & 1257 & 12236 \\
\midrule
\multirow{3}{*}{\begin{tabular}[c]{@{}c@{}}ResNet-34\\(D3)\end{tabular}} & Block-2 & 248 & 227 & 237 & 257 & 271 & 210 & 102 & 247 & 238 & 238 & 1797 \\
\cmidrule(lr){2-13}
 & Block-3 & 721 & 682 & 615 & 761 & 590 & 565 & 486 & 512 & 618 & 552 & 5703 \\
\cmidrule(lr){2-13}
 & Block-4 & 1211 & 1232 & 1195 & 1258 & 1262 & 1198 & 1172 & 1241 & 1192 & 1252 & 12081 \\
\midrule
\multirow{4}{*}{\begin{tabular}[c]{@{}c@{}}VGG-19\\(D4)\end{tabular}} & Block-1 & 126 & 116 & 148 & 177 & 184 & 126 & 77 & 166 & 217 & 215 & 1328 \\
\cmidrule(lr){2-13}
 & Block-2 & 202 & 288 & 248 & 224 & 258 & 307 & 235 & 312 & 342 & 321 & 2498 \\
\cmidrule(lr){2-13}
 & Block-3 & 422 & 442 & 445 & 575 & 498 & 412 & 585 & 593 & 412 & 489 & 4628 \\
\cmidrule(lr){2-13}
 & Block-4 & 1109 & 1142 & 1193 & 1218 & 1154 & 1149 & 1231 & 1103 & 1153 & 1242 & 11494 \\
\bottomrule
\end{tabular}}

\label{tab:num_unique_bv}
\end{table}

\begin{table}[t]
\centering
\small
\renewcommand{\arraystretch}{1.15}
\setlength{\tabcolsep}{8pt}
\caption{Variations in the number of filters used on ImageNet-10 (D1) with ResNet-18 as the forward network. The columns represent: "Common" -- number of filters used in every image; "Total" -- number of filters used in some image or the other; "Avg. \%" -- Average percentage of filters used per Image}
\begin{tabular}{lccc}
\toprule
 & Common & Total & Avg.\ \% \\
\midrule
Block--2 & 35  & 64  & 92 \\
Block--3 & 54  & 128 & 85 \\
Block--4 & 77  & 250 & 69 \\
\bottomrule
\end{tabular}
\label{tab:sparsity_bv}
\end{table}

 The feedback signal at each level or block is in the form of a binary vector that decides the subset of filters used at that level for the current image. Here we present some results on the image-specific nature of the filter selection when we use ResNet-18. Some results for ResNet-34 and VGG-19 are also included. 

Table~\ref{tab:num_unique_bv} shows the number of distinct binary feedback vectors generated by the trained network at the different blocks. It gives the numbers for ResNet-18 on the Imagenet-10(D1) and (D2) data sets, for ResNet-34 on Imagenet-10(D3) and for VGG-19 on Imagenet-10(D4). Each of these data sets has 13,000 images. These results show that higher blocks have more distinct binary vectors. This is intuitively clear because lower convolutional layers would be learning basic feature detectors (which are needed for all images) while more complex feature detectors are learnt in deeper convolutional layers. As can be seen from the table, at block 4, more than 12,000 different binary vectors are generated in response to the 13,000 images for the ResNets, and about 11,500 for VGG-19, showing that the feedback is very much image-specific at block 4. Even at the lower blocks, many distinct binary vectors are generated.  

By bit-wise AND and OR operations on all the generated binary vectors, we can calculate the number of filters at that level used by every image and those used by at least one image. These results are shown for Imagenet-10(D1), in Table~\ref{tab:sparsity_bv}. The table also shows the average
number of filters used per image. At block 4, on the average, less than 70\% of the filters are used by any specific image. However, 250 (out of 256) filters are used for some image or the other. 

\begin{figure}[t]
\centering
\newcommand{\imgw}{0.235\linewidth}

\includegraphics[width=\imgw,trim=0 0 0 25,clip]{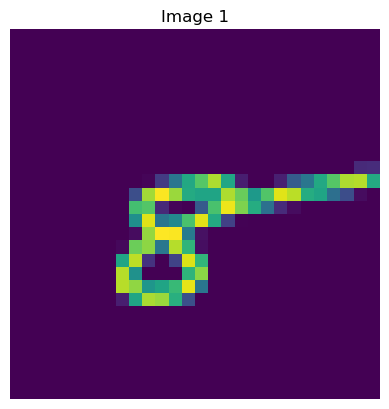} \hfill
\includegraphics[width=\imgw,trim=0 0 0 25,clip]{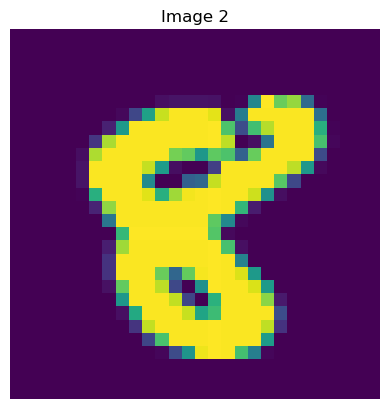} \hfill
\includegraphics[width=\imgw,trim=0 0 0 25,clip]{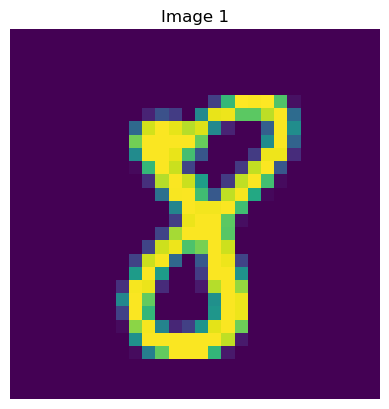} \hfill
\includegraphics[width=\imgw,trim=0 0 0 25,clip]{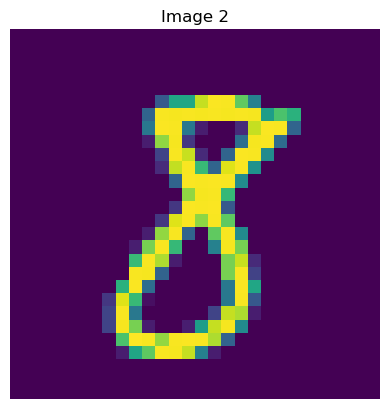}

\vspace{1mm}

\includegraphics[width=\imgw,trim=0 0 0 25,clip]{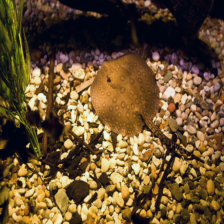} \hfill
\includegraphics[width=\imgw,trim=0 0 0 25,clip]{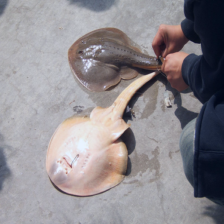} \hfill
\includegraphics[width=\imgw,trim=0 0 0 25,clip]{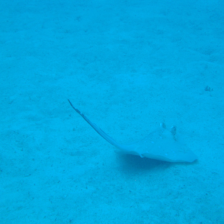} \hfill
\includegraphics[width=\imgw,trim=0 0 0 25,clip]{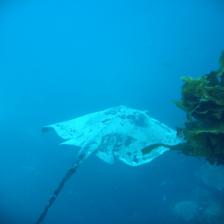}

\vspace{1mm}

\includegraphics[width=\imgw,trim=0 0 0 25,clip]{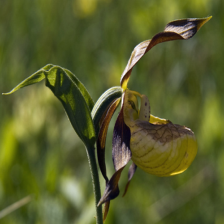} \hfill
\includegraphics[width=\imgw,trim=0 0 0 25,clip]{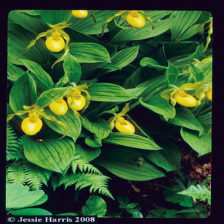} \hfill
\includegraphics[width=\imgw,trim=0 0 0 25,clip]{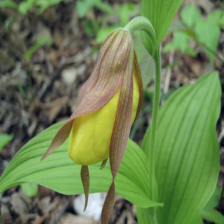} \hfill
\includegraphics[width=\imgw,trim=0 0 0 25,clip]{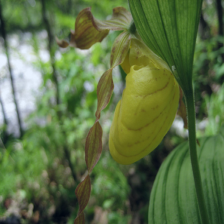}

\vspace{1mm}

\includegraphics[width=\imgw,trim=0 0 0 25,clip]{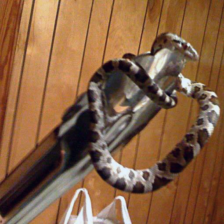} \hfill
\includegraphics[width=\imgw,trim=0 0 0 25,clip]{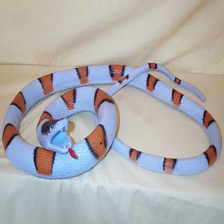} \hfill
\includegraphics[width=\imgw,trim=0 0 0 25,clip]{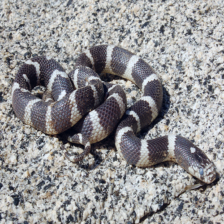} \hfill
\includegraphics[width=\imgw,trim=0 0 0 25,clip]{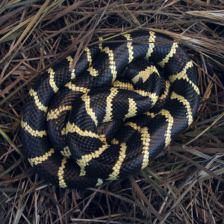}

\caption{Examples of same-class images producing either substantially different or identical binary feedback vectors. In each row, the first two images correspond to the pair with the maximum Hamming distance, while the last two correspond to a pair with identical feedback vectors. Rows 1--4 correspond to MNIST (19 bits), ImageNet-10 (D2) Stingray (75 bits), ImageNet-10 (D2) Slipper orchid (74 bits), and ImageNet-10 (D4) King snake (94 bits), respectively.}
\label{fig:same_class_feedback1}
\end{figure}

\begin{figure}[t]
\centering
\newcommand{\imgwB}{0.235\linewidth}

\includegraphics[width=\imgwB,trim=0 0 0 25,clip]{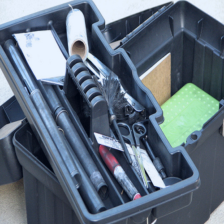} \hfill
\includegraphics[width=\imgwB,trim=0 0 0 25,clip]{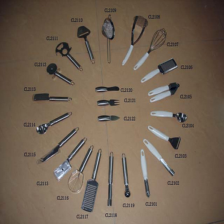} \hfill
\includegraphics[width=\imgwB,trim=0 0 0 25,clip]{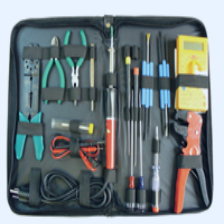} \hfill
\includegraphics[width=\imgwB,trim=0 0 0 25,clip]{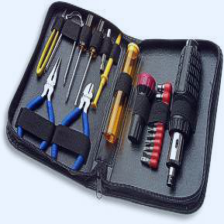}

\vspace{1mm}

\includegraphics[width=\imgwB,trim=0 0 0 25,clip]{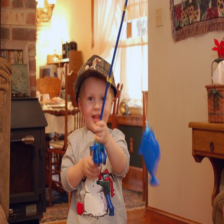} \hfill
\includegraphics[width=\imgwB,trim=0 0 0 25,clip]{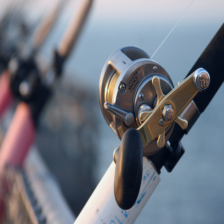} \hfill
\includegraphics[width=\imgwB,trim=0 0 0 25,clip]{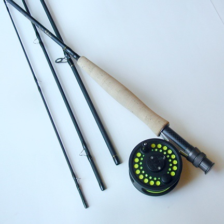} \hfill
\includegraphics[width=\imgwB,trim=0 0 0 25,clip]{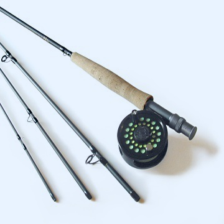}

\vspace{1mm}

\includegraphics[width=\imgwB,trim=0 0 0 25,clip]{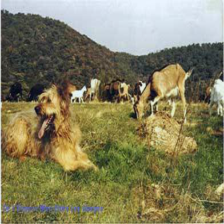} \hfill
\includegraphics[width=\imgwB,trim=0 0 0 25,clip]{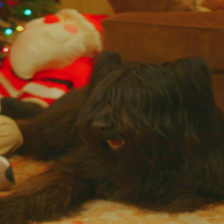} \hfill
\includegraphics[width=\imgwB,trim=0 0 0 25,clip]{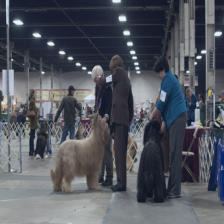} \hfill
\includegraphics[width=\imgwB,trim=0 0 0 25,clip]{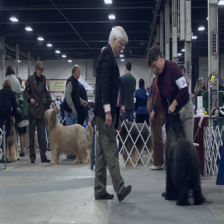}

\vspace{1mm}

\includegraphics[width=\imgwB,trim=0 0 0 25,clip]{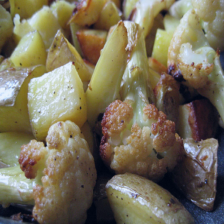} \hfill
\includegraphics[width=\imgwB,trim=0 0 0 25,clip]{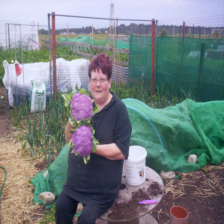} \hfill
\includegraphics[width=\imgwB,trim=0 0 0 25,clip]{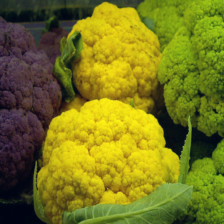} \hfill
\includegraphics[width=\imgwB,trim=0 0 0 25,clip]{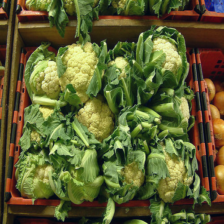}

\caption{Additional examples of same-class images with maximum and minimum Hamming distances between binary feedback vectors. Rows 1--4 correspond to ImageNet-10 (D4) Tool kit (89 bits), ImageNet-10 (D4) Fishing rod (91 bits), ImageNet-10 (D5) Dog (76 bits), and ImageNet-10 (D5) Cauliflower (90 bits), respectively.}
\label{fig:same_class_feedback2}
\end{figure}

We can get some intuitive idea of this image-specific feature selection by looking at pairs of images of the same class that result in similar or dissimilar feedback vectors. Such pairs of images are shown in figure~\ref{fig:imagenet_collage_same_diff}.
In the figure we see that two images that are subjectively very similar have very similar feedback vectors while images that are subjectively dissimilar have dissimilar feedback vectors.
Figure \ref{fig:hamming_horizontal_collage} presents the same intuitive idea in a slightly different manner.  In this figure, as we move from left to right, the images become visually less similar to the left-most image. This trend aligns with the increase in Hamming distance of the corresponding binary feedback vectors.
Figures~\ref{fig:same_class_feedback1} and~\ref{fig:same_class_feedback2} show some more examples of same-class images. In each row, the first two images are the pair of same-class images with the maximum Hamming distance between their feedback vectors, and the last two are a pair with identical feedback vectors (the captions give the distances). The images are from the ImageNet-10 data sets (D2, D4 and D5), except for one row, which is from MNIST.

\begin{figure}[t]
    \centering
    \includegraphics[width=0.49\linewidth]{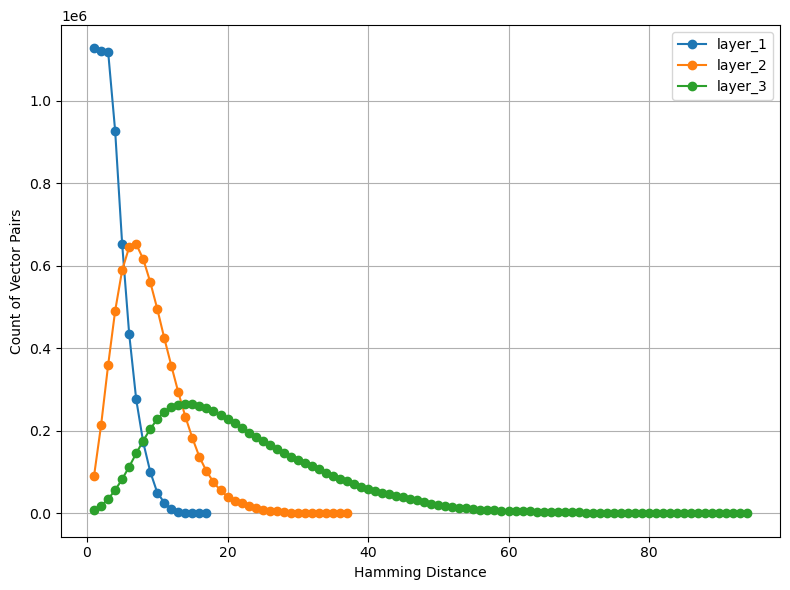}\hfill
    \includegraphics[width=0.49\linewidth]{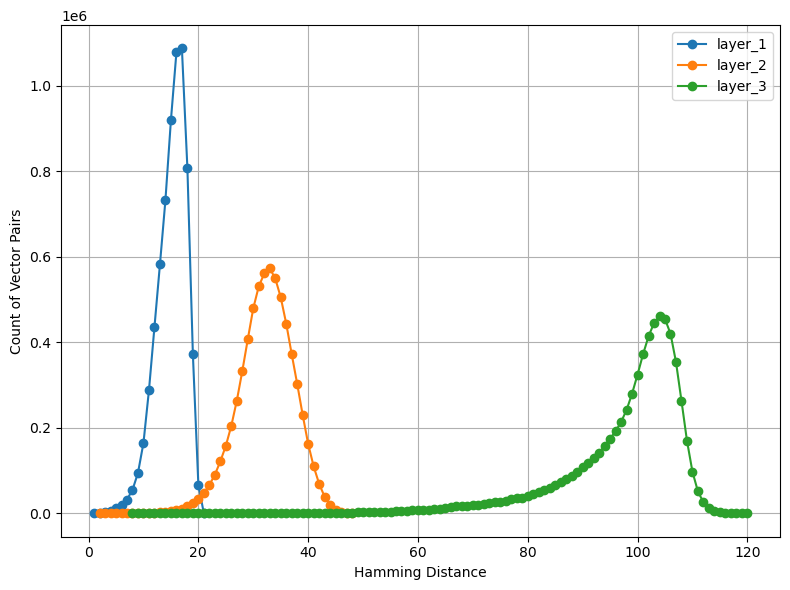}
    \caption{Distributions of Hamming-distance of pairs binary vectors: (a) both images from Class - Jaguar (left panel). (b) one from Class - Jaguar and the other from Class Spider-Monkey (right panel).}
    \label{fig:hamming_dist_analysis}
\end{figure}

It is also empirically observed that the feature selection through feedback is consistent with class specific information. We compute Hamming distances among all pairs of binary vectors, separately for samples belonging to the same class and for samples across different classes. The resulting histograms, shown in the figure~\ref{fig:hamming_dist_analysis}, reveal a clear trend: intra-class distributions are narrow and concentrated around small distances while inter-class distributions are wider. 
This shows that subsets of features chosen for different images in the same class are, on the average, closer than those for images from different classes.

We did an ablation experiment to see the \textit{relevance} of the filters selected by the feedback. For each image we generate the feedback vector and count the number of 1's in it. Then we generate a random binary vector with the same number of 1's and use it for feature selection.  For the ImageNet-10 (D1) dataset, this approach causes the accuracy to drop from $0.942$ to $0.71$, showing that the selected features are indeed relevant and any random combination of the same number of features does not yield good accuracy. 


\subsection{Binary Vs Real-valued Feedback}

In our method, we binarize the sigmoidal output of FBGs to generate binary feedback. We experimented with using the sigmoidal output directly as a weight for the corresponding filter. This consistently decreased the accuracy by about 1 to 2 percentage points. It is also observed that, after training, the pre-binarization outputs of FBGs tend to be near zero or 1. When we use binary feedback, for the trained network, the pre-binarized sigmoidal output of FBGs is either below $0.2$ or above $0.8$ for about 85\% of the test images. Even when we use the sigmoidal output of FBGs as real-valued feedback, after training, this is true for about 80\% of test images.
This amply justifies our design choice of binary feedback.  


\subsection{Ablation Studies}\label{sec:ablation}

We conducted a series of ablation experiments to study the major design choices of ISFS. Unless stated otherwise, these experiments use ResNet-18 as the forward network and the ImageNet-10 (D1) data set.

\noindent\textbf{Number of feedback iterations:}
We studied the effect of the number of feedback iterations. (Here the iterations are counted as in Section~\ref{fb_gen_structure}, as the total number of iterations through the network, so the second iteration is the first one that uses the FBGs.) The binary feedback vectors become highly stable after the first feedback pass. Table~\ref{tab:isfs_mask_stability_bits} shows the cosine similarity, the fraction of bits that change (flip) and the intersection over union (IoU) between the feedback vectors of successive iterations, averaged over all input images, for the feedback at Blocks 2, 3 and 4 (which have dimensions 64, 128 and 256). For example, at Block 4, the average bit-flip rate between iterations
$2\!\rightarrow\!3$ is only $2.22\%$, with a cosine similarity of $0.985$
and an IoU of $0.971$. With further iterations, the variation becomes even
smaller, with only $0.19\%$ of the bits changing between iterations
$5\!\rightarrow\!6$. The feedback at Blocks 2 and 3 behaves similarly. These values are averages over all images, and a few images may still have many bits changing. We therefore also looked at the classification accuracy, where a similar trend is observed (Table~\ref{tab:iteration_accuracy}). A model trained with a single feedback iteration achieves an
accuracy of $0.942$ with one feedback iteration at inference, while additional
iterations result in accuracies of $0.941$, $0.940$, $0.939$, and $0.938$.
Models trained explicitly with multiple feedback iterations, that is, with the same number of iterations in training and at inference, similarly achieve accuracies in the range of $0.940$--$0.942$. Thus, the feedback representation
effectively stabilizes after a single iteration, and we use one feedback iteration in ISFS.

\begin{table}[t]
\centering
\caption{Feedback stability across iterations. We report averages of cosine similarity (sim), fraction of bits that change (flip), and IoU between feedback binary vectors over successive iterations. Dataset used is ImageNet-10 (D1).}
\label{tab:isfs_mask_stability_bits}
\renewcommand{\arraystretch}{1.15}
\small
\setlength{\tabcolsep}{6pt}
\begin{tabular}{ccccc}
\toprule
\textbf{Block} &  \textbf{Transition} & \textbf{sim} $\uparrow$ & \textbf{flip} $\downarrow$ & \textbf{IoU} $\uparrow$ \\
\midrule
\multirow{4}{*}{Block 2} 
 & iteration $2\!\rightarrow\!3$ & 0.9907 & 0.0171 & 0.9818 \\
 &  iteration $3\!\rightarrow\!4$ & 0.9971 & 0.0054 & 0.9942 \\
 &  iteration $4\!\rightarrow\!5$ & 0.9984 & 0.0029 & 0.9968 \\
 &  iteration $5\!\rightarrow\!6$ & 0.9991 & 0.0017 & 0.9982 \\
\midrule
\multirow{4}{*}{Block 3} 
 & iteration $2\!\rightarrow\!3$ & 0.9889 & 0.0195 & 0.9781 \\
 &   iteration $3\!\rightarrow\!4$ & 0.9962 & 0.0066 & 0.9925 \\
 &  iteration $4\!\rightarrow\!5$ & 0.9982 & 0.0031 & 0.9964 \\
 &  iteration $5\!\rightarrow\!6$ & 0.9988 & 0.0020 & 0.9977 \\
\midrule
\multirow{4}{*}{Block 4} 
 & iteration $2\!\rightarrow\!3$ & 0.9850 & 0.0222 & 0.9706 \\
 &  iteration $3\!\rightarrow\!4$ & 0.9953 & 0.0070 & 0.9906 \\
 &  iteration $4\!\rightarrow\!5$ & 0.9979 & 0.0031 & 0.9959 \\
 &  iteration $5\!\rightarrow\!6$ & 0.9987 & 0.0019 & 0.9975 \\
\bottomrule
\end{tabular}
\end{table}

\begin{table}[t]
\centering
\caption{Test accuracy on ImageNet-10 (D1) when $k$ iterations are used at inference. Here $k$ is the total number of iterations (see Section~\ref{fb_gen_structure}), so $k=2$ is the single feedback pass used in ISFS. In the second column the model is trained with $k=2$, and in the third column it is trained with the same $k$ as is used at inference.}
\label{tab:iteration_accuracy}
\renewcommand{\arraystretch}{1.1}
\small
\setlength{\tabcolsep}{10pt}
\begin{tabular}{ccc}
\toprule
$k$ & \textbf{Trained with $k=2$} & \textbf{Trained with $k$} \\
\midrule
2 & 0.942 & 0.942 \\
3 & 0.941 & 0.94 \\
4 & 0.94 & 0.941 \\
5 & 0.939 & 0.942 \\
6 & 0.938 & 0.941 \\
\bottomrule
\end{tabular}
\end{table}

\noindent\textbf{Location of feedback:}
We next studied the contribution of feedback at the three selected ResNet-18 blocks (Table~\ref{tab:ablation_location}). With FBGs trained jointly at all three locations, activating feedback
only at Blocks 2, 3, or 4 during inference gives accuracies of $0.912$, $0.930$,
and $0.928$, respectively. Activating pairs of feedback locations gives
accuracies between $0.932$ and $0.936$, while using all three locations gives
the highest accuracy of $0.942$. We also train separate configurations in which
the FBGs are optimized specifically for the selected feedback locations. In
this setting, individual locations achieve accuracies between $0.932$ and
$0.938$, pairs of locations achieve $0.940$--$0.941$, and feedback at all
three locations again achieves $0.942$. (Recall that the CNN without feedback achieves an accuracy of $0.912$).  These results show that feedback at
individual feature levels can improve performance, while combining feedback across multiple feature levels provides the largest overall improvement.

\begin{table}[t]
\centering
\caption{Test accuracies on ImageNet-10 (D1) with ResNet-18 when feedback is applied to a subset of the blocks. In the second column the FBGs are trained with feedback at all three blocks and the learned feedback is applied only to the subset at inference. In the third column the FBGs are trained with feedback only at the subset, which is also used at inference.}
\label{tab:ablation_location}
\renewcommand{\arraystretch}{1.12}
\small
\setlength{\tabcolsep}{8pt}
\begin{tabular}{lcc}
\toprule
\textbf{Configuration} & \textbf{Trained at all blocks} & \textbf{Trained at subset} \\
\midrule
no ISFS & 0.912 & 0.912 \\
ISFS@2 & 0.912 & 0.934 \\
ISFS@3 & 0.93 & 0.932 \\
ISFS@4 & 0.928 & 0.938 \\
ISFS@2 \& 3 & 0.936 & 0.941 \\
ISFS@2 \& 4 & 0.932 & 0.94 \\
ISFS@3 \& 4 & 0.934 & 0.94 \\
ISFS@2 \& 3 \& 4 & 0.942 & 0.942 \\
\bottomrule
\end{tabular}
\end{table}

\noindent\textbf{FBG architecture:}
We evaluated five architectures for the Feedback Generator to verify that the performance gains do not depend on a very specific design of the FBG. In all of them the forward CNN, the inputs to the FBG and the blocks where feedback is applied are the same, and only the internal architecture of the FBG is varied. Arch-1 is the proposed shared-base architecture described in Section~\ref{sec:setup}. Arch-2 has no shared base: there are three fully independent MLPs, one per block, each with one hidden layer, taking the same input and producing only its own feedback vector ($\mathbb{R}^{512+M}\!\rightarrow\!\mathbb{R}^{256}\!\rightarrow\!\mathbb{R}^{64}$, $\mathbb{R}^{512+M}\!\rightarrow\!\mathbb{R}^{256}\!\rightarrow\!\mathbb{R}^{128}$ and $\mathbb{R}^{512+M}\!\rightarrow\!\mathbb{R}^{256}\!\rightarrow\!\mathbb{R}^{256}$). Arch-3 is a deeper shared base, an MLP with two hidden layers and ReLU activation ($\mathbb{R}^{512+M}\!\rightarrow\!\mathbb{R}^{512}\!\rightarrow\!\mathbb{R}^{256}\!\rightarrow\!\mathbb{R}^{128}$), followed by separate heads as in Arch-1. Arch-4 retains the shared base of Arch-1 but inserts a residual MLP block: after an initial transformation $\mathbb{R}^{512+M}\!\rightarrow\!\mathbb{R}^{256}$ we apply a residual update $h \leftarrow h + g(h)$, where $g(\cdot)$ is an MLP with one hidden layer ($\mathbb{R}^{256}\!\rightarrow\!\mathbb{R}^{256}\!\rightarrow\!\mathbb{R}^{256}$, with ReLU), followed by a compression $\mathbb{R}^{256}\!\rightarrow\!\mathbb{R}^{128}$ before the three heads. Arch-5 uses factorized heads: it keeps a compact shared base ($\mathbb{R}^{512+M}\!\rightarrow\!\mathbb{R}^{256}$) and replaces each head by a multiplicative gating form. For a head of output dimension $d$, we compute two linear projections $Uh, Vh \in \mathbb{R}^{d}$ of the shared feature $h\in\mathbb{R}^{128}$ and combine them element-wise before the sigmoid, that is, $z=\sigma\big((Uh)\odot(Vh)\big)$, followed by binarization.
Despite substantial
differences in architecture and parameter count, all five variants achieve closely comparable accuracies in the range of $0.941$--$0.944$ (Table~\ref{tab:fbg_arch_ablation}). The gain
obtained from image-specific feedback is therefore retained across different
FBG designs. Among these alternatives, the shared-base architecture used in
ISFS provides a compact implementation with only $124{,}736$ additional
parameters, and is therefore used as the default FBG architecture.

\begin{table}[t]
\centering
\caption{FBG architecture ablation: Test accuracies achieved with different architectures for FBG. Each FBG is trained with the same pretrained forward CNN. Dataset used is ImageNet-10 (D2)}
\renewcommand{\arraystretch}{1.12}
\small
\setlength{\tabcolsep}{8pt}
\begin{tabular}{lcc}
\toprule
\textbf{FBG variant} & \textbf{Accuracy}& \textbf{Extra Params} \\
\midrule
Arch-1 & 0.942 & 124,736\\
Arch-2 & 0.941 & 515,584 \\
Arch-3 & 0.942 & 489,792 \\
Arch-4 & 0.944 & 356,160\\
Arch-5 & 0.944 &282,368\\
\bottomrule
\end{tabular}
\label{tab:fbg_arch_ablation}
\end{table}

\noindent\textbf{Two-stage vs.\ end-to-end training:}
We compared the proposed two-stage training procedure with joint end-to-end optimization of the backbone and FBG. In the end-to-end setting, ResNet-18 and the FBGs are trained simultaneously, and the gradients from both the initial prediction and the feedback-refined prediction are propagated jointly through the entire network. Both training strategies benefit from
the feedback mechanism. On ImageNet-10 (D1), for example, the feed-forward
ResNet-18 obtains an accuracy of $0.912$, which increases to $0.925$ with
end-to-end feedback training and to $0.942$ with two-stage ISFS training.
The corresponding ECE values are $0.028$, $0.015$, and $0.005$, respectively.
The same trend is observed across the ImageNet-10 subsets, Caltech-101, Caltech-256, Flowers-102, and Tiny ImageNet (Tables~\ref{tab:acc_end_to_end_training} and~\ref{tab:ece_end_to_end_training}). We therefore use the two-stage
training procedure, which consistently provides the best performance across the evaluated datasets.

\begin{table}[t]
\centering
\caption{Comparison of predictive accuracy between ISFS (two-stage training) and end-to-end training}
\renewcommand{\arraystretch}{1.25}
\small
\setlength{\tabcolsep}{6pt}
\begin{tabular}{lccc}
\toprule
\textbf{Dataset} &\textbf{ResNet-18}& \textbf{ISFS} & \textbf{End to End} \\
& & & \textbf{Training} \\
\midrule
ImageNet-10 (D1) &0.912&0.942  & 0.925 \\
ImageNet-10 (D2) &0.940&0.968  & 0.951 \\
ImageNet-10 (D3) &0.895&0.932  & 0.907 \\
ImageNet-10 (D4) &0.885& 0.916 & 0.901 \\
ImageNet-10 (D5) &0.949& 0.975 & 0.954 \\
Caltech-101  &0.885& 0.902 & 0.894 \\
Caltech-256  &0.674& 0.695 & 0.681 \\
Flowers-102 &0.938& 0.958 & 0.942 \\
Tiny ImageNet &0.720& 0.734 & 0.725 \\
\bottomrule
\end{tabular}
\label{tab:acc_end_to_end_training}
\end{table}

\begin{table}[t]
\centering
\caption{Comparison of Expected Calibration Error between ISFS (two-stage training) and end-to-end training}
\renewcommand{\arraystretch}{1.25}
\small
\setlength{\tabcolsep}{6pt}
\begin{tabular}{lccc}
\toprule
\textbf{Dataset} & \textbf{ResNet-18}& \textbf{ISFS} & \textbf{End to End} \\
&  && \textbf{Training} \\
\midrule
ImageNet-10 (D1) &0.028&0.005  & 0.015 \\
ImageNet-10 (D2) &0.017& 0.002 & 0.012 \\
ImageNet-10 (D3) &0.034&0.003  & 0.019 \\
ImageNet-10 (D4) &0.032& 0.005 & 0.014 \\
ImageNet-10 (D5) &0.015& 0.004 & 0.013 \\
Caltech-101  &0.057& 0.005 & 0.035 \\
Caltech-256  &0.121& 0.022 & 0.086 \\
Flowers-102 &0.051&0.005  & 0.034 \\
Tiny ImageNet &0.164& 0.070 & 0.092 \\
\bottomrule
\end{tabular}
\label{tab:ece_end_to_end_training}
\end{table}

\noindent\textbf{Effect of backbone capacity:}
We additionally evaluated ISFS with a lightweight six-layer convolutional network. The network has six sequential convolutional layers with $64$, $64$, $128$, $128$, $256$ and $512$ channels, each using a $3\times3$ kernel followed by batch normalization and ReLU activation. Max-pooling is applied after the second, fourth and sixth convolutional layers, followed by global average pooling and a fully connected classification layer. The feedback formulation is the same as in ISFS. The top-layer features from the sixth convolutional layer are reduced by global average pooling and concatenated with the first-pass prediction, and a lightweight FBG with a structure similar to that described in Section~\ref{sec:setup} generates binary feedback vectors of dimensions $64$, $128$ and $256$, for the outputs of the first, third and fifth convolutional layers. Apart from replacing ResNet-18 by this network, the feedback generation and the training procedure are identical to those used in ISFS. The improvement obtained using image-specific feature selection is
retained with this substantially smaller backbone. Accuracy increases from
$0.816$ to $0.848$ on ImageNet-10 (D1), from $0.881$ to $0.912$ on
ImageNet-10 (D2), and from $0.382$ to $0.411$ on Tiny ImageNet. The
corresponding calibration errors also decrease substantially; for example,
ECE decreases from $0.1341$ to $0.0524$ on D1 and from $0.1531$ to $0.0426$
on Tiny ImageNet (Tables~\ref{tab:acc_6_layer_conv} and~\ref{tab:ece_6_layer_conv} give the results on all the data sets). The overall performance is lower than with ResNet-18 because of the lower capacity of the network, but ISFS improves both the accuracy and the calibration on all the data sets. Thus, the improvements obtained with ISFS are also observed
with a lower-capacity forward network and are not restricted to the ResNet-18 backbone.

\begin{table}[t]
\centering
\caption{Predictive accuracy of the six-layer convolutional network with and without ISFS}
\renewcommand{\arraystretch}{1.25}
\small
\setlength{\tabcolsep}{8pt}
\begin{tabular}{lcc}
\toprule
\textbf{Dataset} & \textbf{Without ISFS} & \textbf{With ISFS} \\
\midrule
ImageNet-10 (D1) & 0.816 & 0.848 \\
ImageNet-10 (D2) & 0.881 & 0.912 \\
ImageNet-10 (D3) & 0.856 & 0.874 \\
ImageNet-10 (D4) &0.762  & 0.782 \\
ImageNet-10 (D5) & 0.876 & 0.904 \\
Caltech-101  & 0.569 & 0.599 \\
Caltech-256  & 0.395 &0.419  \\
Flowers-102 &0.417  &0.459  \\
Tiny ImageNet & 0.382 & 0.411 \\
\bottomrule
\end{tabular}
\label{tab:acc_6_layer_conv}
\end{table}

\begin{table}[t]
\centering
\caption{Expected Calibration Error of the six-layer convolutional network with and without ISFS}
\renewcommand{\arraystretch}{1.25}
\small
\setlength{\tabcolsep}{8pt}
\begin{tabular}{lcc}
\toprule
\textbf{Dataset} & \textbf{Without ISFS} & \textbf{With ISFS} \\
\midrule
ImageNet-10 (D1) &0.1341  & 0.0524 \\
ImageNet-10 (D2) & 0.1232 & 0.0469 \\
ImageNet-10 (D3) & 0.1323 & 0.0705 \\
ImageNet-10 (D4) & 0.1138 & 0.0484 \\
ImageNet-10 (D5) & 0.1315 & 0.0484 \\
Caltech-101  & 0.1454 & 0.0347 \\
Caltech-256  & 0.1394 & 0.0173 \\
Flowers-102 & 0.1625 & 0.0184 \\
Tiny ImageNet & 0.1531 & 0.0426 \\\bottomrule
\end{tabular}
\label{tab:ece_6_layer_conv}
\end{table}

\noindent\textbf{Effect of batch-normalization statistics:}
We studied three strategies for handling the batch-normalization (BN)
statistics during the feedback pass: \emph{Frozen BN}, where the original
feed-forward statistics are retained for both passes; \emph{Adaptive BN},
where a shared set of statistics is updated using both passes; and
\emph{Dual BN}, where the first pass retains the original statistics and a
separate set is maintained for the feedback pass. The corresponding test
accuracies are $0.942$, $0.939$, and $0.942$, respectively, compared with
$0.912$ for the feed-forward model. Frozen BN and Dual BN therefore provide
the same classification accuracy, while sharing and adapting the statistics
across the two passes gives a slightly lower accuracy. Since the original
feed-forward BN statistics are sufficient to obtain the full improvement
without introducing an additional set of BN statistics, we use Frozen BN in ISFS.

\noindent\textbf{Effect of the binary-gate estimator:}
We compared the straight-through estimator (STE) used in ISFS with
Gumbel-Sigmoid and Binary Concrete estimators, while keeping the backbone,
FBG architecture, initialization, optimization settings, and inference-time
thresholding unchanged. STE and Gumbel-Sigmoid both obtain a test accuracy of
$0.942$, while Binary Concrete obtains $0.936$. Thus, similar performance is
obtained with different approaches for optimizing the discrete feedback gates.


The results show that the gains obtained from binary image-specific feature
selection are retained with different gate estimators. We use STE in ISFS
because it provides a simple formulation and directly supports hard binary feature selection during both training and inference.

\noindent\textbf{Input to the FBG:}
Finally, we studied the contribution of the two sources of information supplied
to the Feedback Generator: the pooled top-layer features and the first-pass
prediction logits. The feed-forward network without an FBG achieves an
accuracy of $0.912$. Using the prediction logits alone increases the accuracy
to $0.922$, while using the pooled features alone gives $0.931$. Combining
the two produces the highest accuracy of $0.942$. The pooled features therefore
provide useful information about the image representation, while the
first-pass logits provide complementary information about the network's
initial prediction. Their combination is used in ISFS to generate the image-specific feedback vectors.

Overall, these experiments support the design configuration used in ISFS:
a single feedback iteration, feedback at all three selected feature levels, a
compact shared-base FBG, two-stage training, Frozen BN statistics, STE for the
binary gates, and the joint use of pooled features and first-pass prediction
logits. The improvements are also retained across alternative FBG designs,
gate estimators, training strategies, and a lower-capacity backbone.

\section{Conclusion}\label{section_5}
In this paper, we presented a novel feedback mechanism for CNNs that we called image-specific feature selection. This is a generic mechanism. It can be added onto many standard CNNs by adding a separate network, namely, the FBG. The FBGs are simple MLPs and the additional weights to be learnt by adding the feedback is very small. We can also incorporate this feedback into a pretrained CNN by training only the FBGs. At inference time we do need two iterations through the CNN because of feedback. This overhead is common to all CNNs with feedback. But since the extra weights due to FBGs is small, the computational complexity of our method is better than other CNNs with feedback. (Some quantitative results are given in Section~\ref{sec:overhead})


What we proposed is an interesting feedback mechanism that enables the network to learn to choose a subset of features tailored for each individual image. The forward network first processes the image using all the filters to arrive at tentative interpretation. Based on this the feedback is generated, and the system decides on the subset of features/filters appropriate for this image, and reprocess the image through the selected subset of features. Using multiple data sets and three different forward networks, we demonstrated that the proposed feedback mechanism improves the performance in terms of both classification accuracy, confidence \& reliability scores. Our experiments used data sets where number of classes varied over 10, 100, 200, and 1000. Some data sets also had severe class imbalance. We also showed that the performance of ISFS compares favourably with a number of relevant baselines from the literature.    Our empirical results also show that the binary feedback vectors are very much image specific. Among images of the same class, the similarity between the feedback vectors does reflect our intuitive notion of similarity between images. 

The idea of image specific feature selection presented here is intuitively appealing.  As we showed, this improves both the accuracy and the reliability scores. This is a novel feedback mechanism and we feel it would be useful in many applications. 


\bibliographystyle{cas-model2-names}

\bibliography{references}


\end{document}